# AIDE: End-to-end agentic AI for inverse structural design of stretchable electronics

Xinyi Lin[1,3], Zheliang Wang[2,3], Lezhi Gu[2,3], Yuyang Zhang[1], Hang Yang[1], Alexander Vladimirov Papazov[1], Xianke Feng[2], Yuhao Xu[1], Shicheng Qiu[1], Na Li[1], Jia Liu[1,*], Nanshu Lu[2,*]

[1] John A. Paulson School of Engineering and Applied Sciences, Harvard University, Cambridge, MA, USA.
[2] Department of Aerospace Engineering and Engineering Mechanics, The University of Texas at Austin, Austin, TX, USA.
[3] These authors contributed equally.
[*] e-mail: nanshulu@utexas.edu, jia_liu@seas.harvard.edu.

# Abstract

Stretchable electronics enable intimate integration with soft, curvilinear and dynamic biological tissues, but their structural design remains slow and expertise-intensive because features that improve stretchability often compromise electrical performance. Here we present AIDE, an autonomous multi-agent framework in which large language models and vision–language models drive an end-to-end reasoning–simulation–optimization loop, coupling finite-element analysis with active-learning optimization to guide each design decision. An AIDE-designed serpentine interconnect for chest-mounted e-tattoos reaches a measured stretchability of 121.6%, eightfold that of the initial user-provided design and within 1% of the simulation prediction. For stretchable interconnects with motif design, AIDE identifies more than three times as many mechanical–electrical Pareto-optimal geometries as random sampling within the same 50-simulation budget. In a human benchmark on a buckling-dominated filamentary serpentine network, AIDE completes inverse design 93-fold faster than novices and 35-fold faster than a domain expert, with the highest score in blinded expert evaluation. These results demonstrate autonomous, efficient and simulation-grounded inverse design of stretchable electronic structures and suggest a scalable route to structural design under coupled mechanical and electrical constraints.

# Introduction

Stretchable electronics are emerging as a key platform for wearable health monitoring, implantable devices and soft robotics, owing to their ability to form mechanically compliant interfaces with soft biological tissues[1-7]. Their design, however, must simultaneously optimize multiple coupled objectives, including mechanical and electrical performance, while satisfying geometric, material, and fabrication constraints that vary across application scenarios[8-14]. For example, mechanical and electrical performance are often in opposition, since geometries that relieve strain typically lengthen the conductive path and thereby increase resistance. Application requirements further complicate structural design, because a chest-mounted electronic tattoo[15], a microscale neural probe[16] and a stretchable display[17] each impose different strain windows, footprints and fabrication limits. Even small geometric changes can substantially alter strain distribution and conductivity[18], so a layout that is optimal for one application rarely transfers to the next (**Fig. 1a**). Structural design must therefore be reformulated for each application, making efficient, scalable design and optimization a persistent challenge for stretchable electronic systems.

Computational tools automate parts of this process. Finite-element analysis (FEA) gives rigorous forward evaluation of candidate structures, while optimization and inverse-design methods—including gradient-based topology optimization[19], Bayesian optimization[20], and deep generative modeling—systematically search design spaces and generate optimized designs[21-24]. Yet these methods largely operate within a design problem that a human has already formulated. An expert must parameterize the problem, define objectives and constraints, construct the finite-element model, and orchestrate the computational workflow. Thus, although optimization within a formulated problem is increasingly automated, formulating the problem and orchestrating the computational loop around it still require substantial expert intervention. Automating this transition from an application requirement to a fully formulated design loop remains a central challenge for the scalable structural design of stretchable electronics.

Recent advances in large language models and vision-language models (LLMs/VLMs) have introduced powerful capabilities in multimodal understanding, reasoning, code generation and scientific problem solving[25-28]. Agentic AI systems built on these foundation models have begun to automate multistep tasks across chemistry, biology, materials science and engineering[29-32]. In many scientific domains, agents can draw on existing data and standardized representations to propose candidate solutions[33-36]. Structural design of stretchable electronics, however, cannot be solved through reasoning alone: the mechanical and electrical performance of each candidate structure depends on its geometry and must be quantitatively evaluated through FEA. Moreover, language models remain unreliable at multistep quantitative reasoning[37-40], so such evaluations cannot be delegated to the model itself. An autonomous design agent must therefore connect reasoning with simulation and optimization, using simulation results to evaluate candidate geometries and guide subsequent designs. Recent finite-element agents have begun to automate simulation itself[41-44], but they remain largely limited to simple geometries and predefined problems, or to modifying preconfigured scripts. They stop short of the end-to-end inverse-design loop that engineering design requires. Executing this loop autonomously is demanding because it chains tens to hundreds of dependent operations[45], with many steps requiring expert knowledge[46]: a geometry whose constraints survive modification, a simulation setup that runs to completion, and design-relevant metrics such as strain or stress extracted from the appropriate simulation outputs. Therefore, integrating LLM reasoning, embedded expert knowledge, FEA and optimization into an end-to-end reasoning–simulation–optimization loop remains a fundamental challenge for engineering AI in electronics.

Here we present an autonomous end-to-end inverse design agent for stretchable electronics (AIDE, **Fig. 1b**). AIDE treats simulation not as a final-step evaluation but as quantitative feedback inside the reasoning and optimization loop: it infers design objectives and engineering constraints from a natural-language scenario, generates candidate geometries, evaluates them by FEA, and chooses next candidates by active learning, iterating until the objective is met. This framework is enabled by three key capabilities (**Fig. 1c**): geometry reasoning turns natural-language descriptions, CAD models and engineering figures into parameterized design spaces, so that formulating the problem no longer requires an expert; the finite-element model sits inside the optimization loop, so that each design iteration is driven by simulated performance rather than qualitative reasoning; and automated interpretation converts solver output into the structured quantities the next iteration consumes, so that the loop can be end-to-end without manual inspection. In addition, iterative reflection and automatic debugging maintain the integrity of the process across the tens to hundreds of dependent operations required by a design problem. We demonstrate AIDE on three design problems of increasing complexity. Starting from the requirement that interconnects in a chest-mounted electronic tattoo tolerate 20% skin strain, AIDE designed a serpentine interconnect whose measured fracture stretch increased from 15.2% to 121.6%. The measured fracture stretch of the optimized design fell within 1% of the simulated prediction, establishing quantitative agreement between autonomous design and experiment. For stretchable interconnects with motif design, which impose competing mechanical and electrical objectives, AIDE identified more than three times as many Pareto-optimal geometries as random sampling within a budget of 50 simulations, enabling efficient exploration of this trade-off. Finally, for a buckling-dominated filamentary serpentine network (FSN) whose peak stress varies non-monotonically with geometry and whose collective deformation is difficult to anticipate by engineering intuition, AIDE reduced the peak local strain from 0.74% (the average over its initial random samples) to 0.42%, a 43% reduction, and in a blinded human benchmark compressed hours of engineering effort into minutes while achieving the highest expert-assigned score. Together, these results highlight the potential of AIDE for inverse design in scenarios where intuition offers limited guidance, and for electronic structures governed by coupled physical constraints.

# Results

## 1. AIDE end-to-end framework from application requirements to electronic structures

To automate the inverse design of stretchable electronics as an end-to-end process rather than isolated simulation or optimization tasks, AIDE is organized as a multi-agent system spanning geometry generation, finite-element simulation, inverse design, and post-processing (**Extended Data Fig. 1**). A Supervisor Agent interprets user requests and routes each task to subagents that translate the interpretation into technical details (**Methods**). Through this coordinated architecture, AIDE autonomously optimizes structures of stretchable electronics based on natural-language design requests.

AIDE closes the design loop through three features: converting design intent into a parameterized geometry, evaluating candidate designs through FEA, and using the quantitative simulation results to select which designs to explore next. A Geometry Agent converts natural-language design requests, CAD models, or figures into geometries ready for downstream FEA. Built upon a customized geometry kernel adapted from FreeCAD[47], the agent robustly perceives, parameterizes, and modifies geometries while preserving the underlying design constraints (**Extended Data Fig. 2**; **Methods**). The resulting parameterized design space is then coupled directly to FEA and active-learning-guided optimization, allowing candidate geometries to be generated, simulated and iteratively refined until the prescribed requirements are satisfied. Rather than merely validating a completed structure, FEA in AIDE evaluates each candidate to inform active-learning selection, grounding design decisions in quantitative simulation rather than qualitative LLM reasoning alone. A Postprocessing Agent subsequently extracts quantitative FEA results, generates visualizations, and interprets key electromechanical behaviors with support from relevant scientific literature (**Supplementary Fig. 1**).

The major challenge for the end-to-end design pipeline is reliable execution, because a single inverse design process involves tens to hundreds of dependent operations. AIDE therefore combines advanced multimodal LLMs/VLMs—including Claude Opus 4.6, Gemini 3.1 Pro, and GPT-5.4[48-50]—with an orchestration framework built on LangChain and LangGraph[51,52] to support coordinated reasoning, contextual memory, multimodal document and geometry understanding, web-based information retrieval, and tool invocation. To improve robustness, AIDE uses iterative reflection, automatic debugging, and state-aware rerouting to detect errors, revise intermediate outputs, and recover from failed execution paths across multi-step engineering tasks.

AIDE is accessed through a web interface built with Streamlit[53] (**Supplementary Fig. 2**). Users can submit natural-language design requests, upload reference papers, CAD models or existing Abaqus scripts, monitor execution of the complete design pipeline, and review generated visualizations and post-processing reports within a unified workspace. Together, these components establish AIDE as an end-to-end framework that transforms application requirements and existing electronic geometries into quantitatively evaluated and optimized designs.

## 2. AIDE reliably closes the autonomous inverse-design loop

Autonomous inverse design requires a design loop to remain valid from geometry generation to simulation, optimization and result interpretation. We therefore tested AIDE across four critical capabilities required to close this loop: preserving geometric design intent, robustly executing simulations, effectively searching constrained design spaces, and reliably extracting engineering outputs. We benchmarked the corresponding specialized agents against general-purpose LLMs at each stage.

We first asked whether the Geometry Agent could enable autonomous geometry modification by recovering and preserving the structural constraints embedded in initial design geometries. We therefore evaluated two complementary capabilities of the Geometry Agent: geometric perception, which identifies structural relations such as connectivity, periodicity, and perpendicularity from input files; and geometric modification, which enforces the detected relations as constraints during geometry updates (**Fig. 2a**). To evaluate these two capabilities, we designed three test geometries of increasing complexity: a rectangle, a rounded rectangle and a serpentine, in which both the number and complexity of structural relations increase (**Methods**; **Supplementary Note 1**). In the perception test, the Geometry Agent identified all structural relations in all three geometries, whereas baseline performance declined as the relations became more complex. For the rectangle, two of the three baselines achieved a full score, whereas all three missed some constraints for the serpentine, with the weakest model identifying only one-seventh of them — indicating that general-purpose LLMs perceive the drawn shape but fail to recover the rules that define it. In a subsequent modification test, we asked AIDE and the baseline LLMs to scale the rounded rectangle and serpentine or adjust their overall dimensions to prescribed values. AIDE reached the prescribed dimensions while preserving all structural constraints for all geometries, whereas every baseline violated at least one constraint for the rounded rectangle and serpentine, returning a geometry that no longer satisfied the design rules. These results show that the Geometry Agent can recover and enforce structural constraints during geometry modification, thereby preserving design intent and providing valid parameterized geometries for downstream inverse design.

However, constraint-preserving geometry alone is insufficient if the resulting simulations cannot be executed reliably. We next asked whether the FEA Script Agent and the FEA Debug Agent could reliably execute a complete simulation and recover from intermediate failures. A simulation workflow chains sequential stages, and an error at any stage can cause catastrophic failure or render the results useless. General-purpose LLMs can generate plausible Abaqus scripts but lack reliable execution and error-recovery capabilities for a complete simulation workflow. To test this capability, we selected a set of representative FEA problems, each requiring a complete workflow from model construction to result extraction, and an expert assessed the correctness of the generated scripts at each stage (**Methods**; **Supplementary Note 2**). First, at the four model-construction stages — geometry creation, meshing, boundary-condition assignment, and material definition — AIDE achieved a perfect score of 100, outperforming the baseline models by 20–40 points (Fig. 2b). The performance gap widened downstream: at output specification, AIDE exceeded the baselines by 60–88 points, and at result extraction by 88–92 points, indicating that errors made at early stages accumulate along the workflow and leave the baselines unable to extract usable results, even when their early stages are largely correct. By iteratively debugging failed scripts and correcting intermediate errors before they propagate, AIDE maintained reliable execution across the complete simulation. At the final simulation-result extraction stage, AIDE achieved a mean score of 92 out of 100, compared with near-zero scores for the baseline LLMs (Fig. 2b). These results demonstrate that AIDE reliably automates the complete FEA workflow and provides the computational foundation for downstream inverse design by (1) generating stage-correct scripts and (2) catching and repairing intermediate failures.

Having established reliable geometry manipulation and simulation execution, we then asked whether AIDE could use simulation feedback to systematically search constrained design spaces rather than reason about optimization qualitatively. To isolate this search capability from the complexity of physical simulations, we evaluated four analytical benchmark tasks with known optima under unconstrained or constrained conditions (**Fig. 2c**; **Methods; Supplementary Note 3**). Although these benchmarks do not capture the full complexity of physical inverse design, they directly probe a core capability of an inverse-design agent: iteratively proposing candidate designs, evaluating them through an objective function, and using the resulting feedback to guide subsequent search. Because LLMs can directly write optimization algorithms, this evaluation specifically compares AIDE, which leverages optimization libraries and dedicated execution tools, against unassisted baseline LLMs that rely solely on their internal code-generation and reasoning capabilities. First, on the constrained single-objective optimization tasks, AIDE achieved the highest mean scores among all models under all constraint conditions. We then evaluated the models on multi-objective optimization tasks, where multiple competing objectives had to be considered simultaneously. As the objectives became increasingly coupled and the search problem more complex, the baseline models degraded, whereas AIDE maintained stable performance. This contrast indicates that general-purpose LLMs can handle relatively simple single-objective searches, but struggle to optimize effectively when multiple objectives must be balanced simultaneously. Across the four tasks, AIDE outperformed the next-best model by 5.8% on average and the weakest by 38.6%. Together, these results show that AIDE can perform optimization with constraints and remain robust as objective coupling increases, supporting its use as an optimization component within an autonomous inverse-design framework.

Finally, an autonomous end-to-end inverse design workflow must terminate in traceable, human-readable analysis rather than raw solver files. We challenged the Postprocessing Agent with 20 tasks spanning five levels of increasing difficulty, from generating field visualizations to extracting performance metrics from raw Abaqus output databases (**Methods**; **Supplementary Note 4**). AIDE maintained near-perfect performance, scoring on average 49% higher than the baseline models (**Fig. 2d**). In contrast, the baselines handled the simple visualization tasks but deteriorated sharply once a task required locating specific quantities in the output database, with the weakest model failing most tasks. From the extracted information, the Postprocessing Agent can further generate traceable reports (**Supplementary Fig. 3**), completing the workflow from raw FEA outputs to interpretable engineering results. Together, these benchmarks establish the four capabilities required to close the end-to-end inverse-design loop: preserving design intent, executing simulations reliably, systematically searching constrained design spaces, and generating traceable analyses.

## 3. AIDE translates application requirements into experimentally validated stretchable electronics

Having established a reliable end-to-end inverse design framework, we next asked whether AIDE could autonomously transform a concrete design requirement into an optimized, experimentally validated stretchable interconnect through the complete reasoning–simulation–optimization loop.

We selected Au serpentine interconnects on an SU-8 substrate as a representative inverse-design problem for stretchable electronics. For chest-conformable electronic tattoos, human-subject measurements have shown that the maximum tensile strain in the central chest region is below 20%[15]. We therefore specified the application requirement: design an interconnect that remains mechanically robust under 20% global tensile deformation by minimizing the maximum local strain. We first confirmed that AIDE successfully recovered the governing geometric parameters and constraints and converted the structure into a parameterized design space. Valid candidate structures could then be generated automatically for subsequent inverse design (**Fig. 3a**). We next evaluated whether AIDE could autonomously execute end-to-end simulation-in-the-loop design optimization under these application constraints. Beginning with random exploration and continuing with active-learning-guided optimization, AIDE completed 50 sequential optimization iterations (30 random samples followed by 20 active-learning iterations). As optimization proceeded, candidate designs progressively shifted towards lower maximum local strain, and the optimized design exhibited substantially reduced strain localization at the target global deformation (**Fig. 3b**). These results demonstrate that AIDE can autonomously navigate a constrained engineering design space and iteratively improve the mechanical robustness of stretchable interconnects through simulation-in-the-loop design optimization.

To experimentally validate the optimization trajectory, we fabricated the initial, intermediate, and optimized serpentine interconnects and completed the design–validation loop for the stretchable serpentine electronics (**Extended Data Fig. 3**; **Methods**). Numerical results from AIDE and experimental measurements consistently showed progressively improved stretchability across the initial, representative intermediate, and optimized structures (**Fig. 3c,d**; **Supplementary Note 5**; **Supplementary Fig. 4**; **Supplementary Videos 1–3**). The measured fracture stretches were 15.2%, 52.0%, and 121.6% for the initial, intermediate, and optimized designs, respectively, closely matching the corresponding simulated values of 15.3%, 49.4%, and 120.7% (**Fig. 3e**). The optimized structure therefore increased the experimentally measured fracture stretch approximately eightfold relative to the initial input design while preserving close quantitative agreement between simulated and experimental results. This agreement is important because the autonomous design loop is useful only if improvements found by optimization against FEA survive fabrication and experimental testing; it shows that the reasoning–simulation–optimization loop remains predictive for real stretchable electronics.

Together, these results demonstrate that AIDE autonomously navigates a constrained engineering design space of stretchable electronics by iterating between LLM reasoning and quantitative simulation, carrying a stretchable interconnect from an application requirement to an experimentally validated design.

## 4. AIDE discovers diverse Pareto-optimal electronic designs within a limited simulation budget

Real stretchable electronics require structures that balance multiple, often competing, performance requirements. For example, across applications from skin-mounted devices to microscale neural interfaces, interconnects must accommodate deformation while maintaining low resistance[11,16,54] — a trade-off that intensifies with miniaturization, because smaller cross-sections improve stretchability but raise resistance. Structural design of stretchable electronics is therefore a multi-objective task in which no single geometry is optimal for all requirements; instead, a set of Pareto-optimal solutions exists along the trade-off between mechanical reliability and electrical performance.

Manual design and parameter sweeps rely on forward exploration and become inefficient as the geometric design space expands. Data-driven inverse design offers a more efficient route by systematically mapping the performance landscape across the design space, but existing workflows still require extensive human effort to configure simulations and adapt the computational process across different design tasks. We therefore asked whether AIDE could autonomously discover multiple Pareto-optimal solutions within a limited simulation budget through closed-loop reasoning, simulation, and active-learning-guided inverse optimization.

We challenged AIDE with the design of a stretchable interconnect with motif design adapted from Vachicouras et al.[54], in which two geometric parameters, the motif characteristic length a and the motif radius r (Fig. 4a), impose a trade-off between mechanical stretchability and electrical resistance (**Fig. 4b–d**, **Extended Data Fig. 4**). To benchmark the optimization efficiency of AIDE, we first exhaustively sampled the two-dimensional design space (1,574 designs, of which 120 are Pareto-optimal) to establish a ground-truth Pareto front, which was not provided to AIDE during optimization. Each candidate was assigned a Pareto score according to its distance from the reference front, with scores approaching 1.0 indicating Pareto-optimal solutions (**Fig. 4e,f).** Starting from 30 randomly sampled designs, AIDE used a surrogate-assisted active-learning loop to iteratively select 20 additional candidates for simulation **(Fig. 4g,h**). Within a budget of only 50 simulations, the active-learning trajectory identified more than three times as many high-scoring designs (Pareto score > 0.98) as pure random sampling, demonstrating substantially higher sampling efficiency for discovering mechanically and electrically Pareto-optimal solutions (**Fig. 4i**). The density of high-scoring designs progressively increased during optimization, indicating that AIDE efficiently concentrated computational resources on the highest-performing regions of the design space rather than uniformly exploring candidate geometries.

The forward design motifs reported in the original study showed a distribution comparable to the initial random samples, with only a small number of designs located on or near the Pareto front[54]. In contrast, AIDE populated the mechanical-electrical Pareto front with multiple optimized geometries using only 50 simulations, outperforming both the forward-designed geometries from the literature and random exploration (**Fig. 4j**). Collectively, these results demonstrate that AIDE can efficiently discover diverse Pareto-optimal stretchable electronic geometries from a limited simulation budget, providing an autonomous route for multi-objective design in stretchable electronic systems.

## 5. AIDE accelerates the design and optimization of FSN with expert-level performance

A key question for AIDE is whether it remains effective when the relationship between design parameters and device performance is difficult to anticipate. Having shown that AIDE can close the inverse-design loop and recover Pareto-optimal trade-offs, we next asked how it performs, relative to human engineers, where intuition fails.

We selected as the benchmark problem an FSN under 10% biaxial stretch, for which the parameter–performance relationship is difficult to predict (**Fig. 5a**). The structure comprises a 5 mm × 5 mm orthogonal copper FSN, 5 µm thick, with the arc radius $R$ and the trace width $w$ as the independent design variables. The design objective is to minimize the peak von Mises stress at the target deformation. Unlike the predominantly in-plane deformation of an isolated serpentine, this FSN undergoes coupled buckling and out-of-plane rotation under biaxial loading[55-57]. At junctions, neighboring filaments impose geometrically incompatible rotations, producing short-wavelength and spatially heterogeneous buckling modes (**Fig. 5b,c**). Consequently, the relation between the design variables and peak stress is non-monotonic, making the direction of structure optimization difficult to anticipate from intuition alone. AIDE first solved the inverse-design task autonomously, running a 20-simulation campaign — 10 random samples followed by five active-learning rounds, each having two simulations. It produced fabrication-feasible geometries and converged post-buckling solutions in all inverse-design simulations, and reduced the peak local strain from 0.74%, averaged over its initial random samples, to 0.42%, a 43% reduction (**Fig. 5d**).

We did not include unassisted general-purpose LLMs as an end-to-end baseline because they seldom produced correct simulation or optimization results in the sub-agent tests and could not reliably complete forward analyses or optimization tasks without human intervention. Human engineers using general-purpose AI coding assistants therefore provided the most relevant practical baseline. We benchmarked AIDE against five human participants who received the same task specification, design-variable bounds and fabrication constraints (**Supplementary Note 6**): one expert in mechanical simulation for both tasks, one participant experienced in forward simulation but a novice in inverse design, and three novices in both tasks (**Supplementary Note 7**). Participants were permitted, but not required, to use general-purpose AI coding assistants (**Methods**).

To evaluate design quality independently of speed, an expert evaluator scored all submissions blind against a fixed 100-point rubric covering geometry, materials and sections, analysis steps, boundary conditions, mesh and results for the forward task, and design-space parameterization, optimization strategy and final performance for the inverse task (**Methods**; **Supplementary Notes 8 and 9).** On the forward task, human scores ranged from 70 to 92 (mean 84 ± 11), whereas AIDE scored 97 (**Fig. 5e**). Human active working time ranged from 0.5 to 4.8 h (mean 3.0 h), dominated by geometry construction and by debugging the buckling and post-buckling analysis, whereas AIDE completed the same task in 13.3 min (**Fig. 5f**), placing it in the lower-left region of the time–performance map (**Fig. 5g**).

On the inverse task, human scores ranged from 40 to 93 (mean 69 ± 20), whereas AIDE scored 96, the highest blinded evaluation score among all submissions (**Fig. 5h**). Importantly, a score of 60–70 did not guarantee a usable design, as the rubric awarded partial credit across workflow modules. Many such submissions ran to completion and returned stress values but remained physically invalid because of nonperiodic or self-intersecting geometries, inadequate meshes, or improper buckling treatment. Human active time ranged from 1.4 to 7.4 h (mean 4.1 h), whereas AIDE used 181 s of reasoning and orchestration in total, or 9.1 s per design, with solver execution proceeding unattended (**Fig. 5i**). On the inverse task, AIDE was thus 93-fold faster than the novice participants and 35-fold faster than the domain expert, again occupying the lower-left region of the time–performance map (**Fig. 5j**). Summed over both tasks, AIDE compressed a mean of 7.1 h of human active engineering time into 16 min.

Together, these results show that AIDE shifts the time–performance frontier of stretchable electronics design in both speed and quality. On a benchmark inaccessible to intuition, AIDE achieved the highest score on both tasks — exceeding the novice mean by 52% and matching the domain expert, both on the inverse task — while compressing hours of human active engineering time into minutes. The principal advantage was therefore not simply faster script generation, but the ability to sustain a complete, quantitatively grounded engineering process without requiring continuous domain-expert intervention.

## Discussion

Structural design remains a major challenge in stretchable electronics because mechanical and electrical performance are strongly governed by structure and often cannot be predicted from intuition alone. Here we demonstrate AIDE, an end-to-end inverse-design multi-agent framework for the design and optimization of stretchable electronics. Starting from an application requirement, AIDE identifies the design constraints, generates candidate geometries, evaluates their mechanical response by FEA and uses the simulation results to select the subsequent optimization direction. Across three design problems of increasing complexity, AIDE produced an optimized interconnect with a measured fracture stretch of 121.6%, within 1% of its simulated prediction; identified a mechanical–electrical Pareto frontier for a stretchable interconnect with motif design using only 50 simulations; and optimized a buckling-dominated FSN in which performance varies non-monotonically with geometry. Together, these results demonstrate autonomous inverse design across single-objective, multi-objective and non-monotonic structural design problems.

An important aspect of this approach is the integration of inverse design based on active learning with FEA. In existing agents, simulation is generally used to evaluate a geometry after it has been proposed, and the parameter sweep or optimization is largely driven by qualitative LLM reasoning. In AIDE, the Inverse Design Loop Agent selects the next candidate using surrogate-model-guided Bayesian optimization, enabling efficient search for optimal candidates. When the Inverse Design Loop Agent was removed, optimization based on qualitative LLM/VLM reasoning alone showed less consistent and less efficient exploration, requiring human expert intervention (**Supplementary Fig. 5**). These results further support the importance of quantitative feedback for design problems involving coupled or non-monotonic relations between geometry and performance.

The current implementation has several limitations. The geometry representation is limited to two-dimensional structures, which include many layouts used in stretchable and flexible electronics but do not represent devices with substantial three-dimensional features. AIDE is most reliable when an existing design, such as a CAD file or a figure from a publication, is available from which geometric relations can be extracted. Generation directly from natural-language descriptions is also possible (**Supplementary Fig. 6**), although additional user clarification can be required to reproduce the intended geometry. In addition, AIDE is currently focused on Abaqus-based structural mechanics, and extension to coupled thermal, fluid, and electromagnetic problems will require incorporating additional Abaqus multiphysics capabilities or integrating other multiphysics solvers into the workflow. The modular architecture can support such integration, although this capability has not been demonstrated in this work.

The end-to-end agentic AI developed in this work enables structural design and optimization of stretchable electronics with reduced active engineering effort and is applicable to problems in which the relation between geometry and performance is difficult to determine directly. The approach could be extended to other electronic structures whose performance can be evaluated by numerical simulation, including thermal management structures, electromagnetic layouts and microelectromechanical systems. Integration with automated fabrication and characterization could further incorporate experimental measurements into the design loop, allowing subsequent geometries to be selected using both simulated and measured performance. We envision this approach as a step towards more automated design and optimization of electronic devices.

# Methods

## 1. AIDE workflow

### System overview

We developed AIDE, an autonomous inverse design agent for stretchable electronics, as a multi-agent framework for autonomous finite-element analysis (FEA) and simulation-driven optimization. AIDE adopts a hierarchical three-tier architecture inspired by recent agentic reasoning systems[25,26]. The first tier consists of a central reasoning host responsible for workflow orchestration and state management. The second tier contains specialized agent servers that perform geometry reasoning, simulation generation, execution, debugging, optimization, and post-processing. The third tier consists of external engineering environments, including Abaqus finite-element solvers, geometric design files, simulation databases, engineering literature, and domain-specific knowledge repositories. The framework comprises six primary agents:

1. Supervisor Agent
2. Geometry Agent
3. FEA Script Agent
4. FEA Debug Agent
5. Inverse Design Loop Agent
6. Postprocessing Agent

All interactions between agents are coordinated through the Supervisor Agent. All agents are implemented within a LangGraph state-machine architecture.

### Supervisor Agent

The Supervisor Agent coordinates AIDE by routing tasks to specialized agents based on the user request and shared system state, including available files, scripts, simulation results, geometry status, optimization progress, retry count and design budget. It selects the next action among geometry processing, FEA script generation, simulation and debugging, inverse design, post-processing, user response and termination, while maintaining the shared state. In this framework, the Supervisor Agent is the only component with global routing authority, while the other agents perform task-specific operations. This design supports deterministic execution, reproducibility, and traceability across lengthy engineering tasks.

The Supervisor Agent also enforces dependencies between workflow stages, ensuring that each stage is initiated only when its required inputs are available. For DXF-based tasks, it determines whether the geometry should be simulated directly, parameterized or modified. For inverse design, it translates the user-defined goal into design variables, fixed values, objectives and constraints, then manages the iterative design loop by tracking simulation results, candidate geometries, and failed simulations until the design budget or retry limit is reached.

### Geometry Agent

The Geometry Agent converts input CAD geometries into editable parametric representations for simulation and inverse design. It parses DXF files into structured geometric entities and analyzes their connectivity, periodicity and geometric constraints to identify independent design parameters. A two-dimensional constraint solver is used to verify that parameter modifications preserve geometric consistency and avoid over-constraining the design. The agent then applies user- or optimizer-specified parameter changes, resolves the updated geometry and exports the modified DXF for subsequent finite-element simulation and optimization.

### FEA Script Agent

The FEA Script Agent translates task specifications, including material properties, boundary conditions, and geometry, into executable Abaqus Python scripts. The agent constructs the script from the most appropriate source, including provided scripts, curated examples, Abaqus references, or uploaded DXF geometry. For DXF-based workflows, it directly converts imported drawings into Abaqus parts, deriving mesh and boundary sets to preserve the original topology. To ensure reliable automated execution, the agent enforces analysis-type consistency and corrects common scripting errors regarding units, model types, and section assignments. For inverse-design tasks, it streamlines candidate evaluation by updating DXF paths and job names within a validated baseline script. Finally, it outputs a structured package containing source code, execution commands, and metadata required by the downstream FEA Debug Agent.

### FEA Debug Agent

The FEA Debug Agent executes generated Abaqus scripts and verifies the resulting simulation outputs. Before execution, it performs pre-flight checks for common script and job-submission errors, then launches the simulation through Abaqus in noGUI mode. Execution is considered successful only when the process completes and a valid output database containing usable analysis results is generated. If a run fails, the agent diagnoses the error, applies targeted script corrections and reruns the simulation within a controlled retry loop. During inverse-design tasks, these corrections are constrained to preserve the selected candidate geometry and simulation target. The process continues until a valid script-output pair is obtained or the retry limit is reached, after which the execution results and diagnostics are returned to the Supervisor Agent.

### Inverse Design Loop Agent

The Inverse Design Loop Agent performs inverse design using four tools for optimization-state tracking, initial candidate generation, surrogate-model-guided candidate selection and simulation-result updating. Given the design space, objectives, constraints, previous simulation results and remaining design budget, it first generates feasible random candidates for initial sampling. Once sufficient data are collected, Bayesian regression surrogate models are trained to predict objective values and select subsequent candidates based on predicted performance and uncertainty[20,58,59]. The models are updated after each simulation until the design budget is exhausted, while tracking the best single-objective or Pareto-optimal multi-objective designs.

### Postprocessing Agent

The Postprocessing Agent converts completed FEA results into plots and summary reports based on the user request. It receives the simulation output database (ODB), requested results, analysis step, unit system, and output location from the Supervisor Agent. The agent maps each requested physical quantity to the corresponding ODB field, component, invariant, aggregation method, and plot type, using the available simulation outputs to resolve unclear mappings. It then extracts the required data from the ODB and generates contour plots, time-series plots, or variable relationships such as stress-strain and force-displacement curves. Once processing is complete, it saves the generated figures and produces a report summarizing the requested results.

### FEA Knowledge Base

AIDE uses a searchable FEA knowledge base to support Abaqus script generation and debugging. The knowledge base combines validated Abaqus simulation examples with searchable API documentation, providing reusable modeling patterns for model setup, solver execution, output extraction, and Abaqus API usage. During script generation or debugging, the relevant agents query this knowledge base to retrieve examples and documentation that match the requested analysis type or observed error. Retrieved examples help the system follow working Abaqus modeling patterns, while documentation retrieval reduces errors involving unsupported arguments, missing imports, or incorrect object usage.

### Human–AI collaborative interface

AIDE provides a human–AI interface implemented in Streamlit for submitting tasks, managing files, and reviewing simulation outputs. Users can submit natural-language requests, upload geometry or simulation files, review generated scripts, monitor progress, and inspect intermediate or final results. Uploaded files are organized in the active workspace and incorporated into the shared system state, allowing the agents to use them during geometry processing, script generation, simulation execution, inverse design, and post-processing. The interface allows users to track and review each stage of the autonomous execution process without manually coordinating the underlying agents.

## 2. Agent Benchmarks

To quantitatively evaluate the individual agents within AIDE, we constructed four agent-specific benchmarks covering geometry reasoning, FEA script generation and execution/debugging, simulation-driven inverse design, and post-processing of simulation outputs. Each benchmark isolates the corresponding agent while keeping task definitions and evaluation protocols fixed. AIDE and baseline LLMs were evaluated using identical prompts and scoring criteria. Baseline LLMs were provided with general-purpose code generation and execution capability, enabling them to write and execute scripts and to interact with the local file system, but did not have access to AIDE's domain-specific tool wrappers or retrieval-augmented knowledge base.

## Geometry Agent Benchmark

The Geometry Agent benchmark evaluated the ability of the Geometry Agent to interpret CAD geometries, perform user-specified geometric modifications, and generate valid editable geometries for downstream finite-element simulation. The benchmark comprised representative DXF geometries of increasing geometric complexity, including a rectangle, a rounded rectangle, and a serpentine interconnect, spanning simple primitives to periodic stretchable electronic layouts. For each benchmark task, the Geometry Agent received an input DXF file together with a natural-language modification request. This benchmark includes two such requested modifications: (1) uniformly scaling the entire geometry by a factor of two along both the X and Y axes, and (2) adjusting the overall width and length of the geometry to prescribed values that are not proportionally scaled. Performance was evaluated using four criteria (**Supplementary Note 1**): (1) successful interpretation of the input geometry, (2) correctness of the requested geometric modification, (3) successful generation of the modified DXF file, and (4) execution reliability, defined as successful completion without runtime errors and generation of a valid, readable DXF file. Geometric correctness was verified directly from the generated CAD geometry, whereas file validity was confirmed through automated DXF parsing.

## FEA Script Agent, FEA Debug Agent Benchmark

The FEA Script Agent and FEA Debug Agent were benchmarked jointly to evaluate their ability to translate high-level simulation requests into complete, executable finite-element workflows and to recover autonomously from scripting and runtime errors. A set of five representative FEA problems was constructed, each requiring a full workflow from model construction to result extraction and spanning a range of geometries, loading conditions, and analysis types. For each task, AIDE and the baseline LLMs generated Abaqus scripts intended to build, execute, and post-process the corresponding simulation.

Because LLM-generated simulation scripts cannot be executed reliably within a single automated pipeline—scripting or runtime failures at any intermediate stage prevent uniform programmatic scoring—each generated workflow was executed and assessed manually by an expert reviewer with a background in FEA, following a predefined objective scoring rubric (**Supplementary Note 2**). Each workflow was scored along six dimensions corresponding to the stages of a complete simulation: geometry, mesh, boundary conditions, material definition, output specification and result extraction. Each dimension was rated on a six-level scale from 0 to 5, where 5 denotes a fully correct and directly usable result, 3 a partially correct result requiring manual correction, and 0 a missing, failed, or non-functional result. Scoring each stage independently isolated where in the workflow a given model succeeded or failed, rather than crediting only the final simulation outcome. Dimension scores were converted to percentages and averaged across the five problems; we report these per-stage means ± s.e.m., with individual problems shown as points (**Fig. 2b**).

## Inverse Design Loop Agent Benchmark

The Inverse Design Loop Agent benchmark evaluated the ability of the Inverse Design Loop Agent to identify high-performing candidate designs under constrained and multi-objective optimization settings. Four representative black-box optimization problems were constructed, covering constrained single-objective optimization and multi-objective optimization under both simple and complex response landscapes. These benchmark tasks represent two common engineering optimization scenarios: identifying the best feasible design under prescribed constraints and resolving trade-offs among competing performance objectives. For each benchmark task, candidate designs were generated within predefined parameter bounds and evaluated using hidden objective and constraint functions. The Inverse Design Loop Agent proposed new candidates using its surrogate-guided optimization strategy based on the accumulated optimization history. Performance was evaluated using a task-specific 100-point scoring rubric (**Supplementary Note 3**). For constrained optimization tasks, scores reflected the quality of the best feasible solution relative to a hidden near-optimal reference. For multi-objective optimization tasks, scores were computed using normalized hypervolume, which quantified the coverage of the hidden reference Pareto frontier. Scores were averaged across repeated optimization runs.

## Postprocessing Agent Benchmark

The Postprocessing Agent benchmark evaluated the ability of the Postprocessing Agent to interpret natural-language analysis requests and automatically extract the corresponding engineering results from Abaqus output databases (ODB). The benchmark consisted of 20 representative post-processing tasks spanning five levels of analytical complexity: field visualization, scalar extraction, time-history analysis, derived physical quantities and multi-variable analysis. These task categories represent progressively more complex engineering analyses commonly performed during finite-element interpretation. For each benchmark task, the agent received an ODB together with a natural-language request and generated the required engineering artifacts, including contour visualizations, response curves, scalar summaries, evidence files, or combinations thereof depending on the requested analysis. Performance was evaluated using an artifact-based 100-point scoring rubric (**Supplementary Note 4**). Fifty points were assigned for successful generation of the requested primary artifact, while the remaining points evaluated correctness of field-variable selection, temporal or spatial analysis strategy, numerical evidence supporting reported results, execution reliability, and successful task completion. Scores were averaged across the four benchmark tasks within each difficulty level.

# 3. Experiment

## Fabrication of serpentine interconnects

The fabrication of stretchable serpentine electronics began with cleaning a 4-inch thermal oxide silicon wafer (University Wafer). The wafer was sequentially rinsed with acetone, isopropanol (IPA), and deionized (DI) water, followed by drying with a nitrogen stream and exposure to 100

W oxygen ($O_2$) plasma (40 sccm $O_2$) for 5 min. A dextran sacrificial layer was spin-coated at 3000 rpm for 30 s, followed by a hard bake at 70 °C for 1 h. Next, the bottom SU-8 encapsulation layer was patterned. SU-8 6002 was spin-coated at 2000 rpm for 30 s and pre-baked at 60 °C for 1 min, then at 95 °C for 1 min. SU-8 was exposed to 100 $mJ/cm^2$ UV light and post-baked at 60 °C for 1 min, followed by 95 °C for 1 min. The SU-8 was developed in SU-8 developer for 90 s, rinsed with IPA for 30 s, and blown dry, followed by a hard bake at 180 °C for 1 h. Then the gold interconnect layer was patterned: photoresist (PR) S1822 was spin-coated at 3000 rpm for 30 s, pre-baked at 110 °C for 1 min, exposed to 100 $mJ/cm^2$ UV light and developed in MIF-319 developer for 1 min. Next, a 5/50 nm Cr/Au layer was deposited onto the patterned bottom SU-8 layer using an electron-beam evaporator (Denton), and the PR was lifted off in Remover PG for 5 h. Finally, the serpentine electronic structure was released from the wafer in DI water and transferred onto a customized tensile stretching holder for the stretching test.

### Stretching test for serpentine interconnects

Tensile mechanical tests were performed using a custom-designed tensile testing system. The tensile force was measured using a 10 N load cell (uxcell) connected to an NI-9237 data acquisition module. Simultaneously, the electrical resistance was monitored using a custom-designed voltage divider circuit interfaced with an Analog Discovery 2. Force and resistance were acquired synchronously throughout the tensile tests. Tensile displacement was applied at a constant rate of 0.5 mm/s using a motorized linear stage. The fabricated samples were mounted across a silicon wafer with a gauge length of 12 mm prior to testing. Both ends of the samples were electrically connected using copper wires and secured to the silicon substrate with Krazy Glue. The substrates were then attached to the load cell and the linear stage using hot glue. Unless otherwise specified, all tensile tests were performed with the samples fully submerged in water.

### Alignment with FEA simulation and failure criteria

Three-dimensional non-linear FEA was conducted using Abaqus/CAE to investigate the mechanical response, deformation modes, and failure mechanisms of the serpentine interconnects under uniaxial stretching. Because the deposited gold (Au) conductive layer is ultrathin relative to the polymer base, its mechanical contribution to the overall structural rigidity is negligible and was thus omitted from the mechanical model. The SU-8 substrate (thickness 3 µm) was modeled as an isotropic linear elastic material with a Young’s modulus of 2.2 GPa and a Poisson’s ratio of 0.25[16]. To accurately capture out-of-plane post-buckling behavior during extension, a small initial geometric imperfection was introduced into the mesh. This perturbation was obtained by performing a linear buckling analysis and applying the displacement pattern of the first five buckling modes prior to non-linear static simulation. Because SU-8 exhibits brittle fracture behavior, mechanical cracking directly interrupts the conductive path. Consequently, the experimentally observed sharp increase in electrical resistance was mapped to the onset of localized mechanical failure in FEA, defined as the point at which the maximum principal strain reaches or exceeds the fracture strain of SU-8 ($\varepsilon = 0.0265$; Supplementary Note 5).

## 4. Human time-performance benchmark

Five participants completed the same forward-simulation and inverse-design tasks as AIDE, with identical task specifications, design-variable bounds and fabrication constraints (**Supplementary Note 6**). Active working time was recorded with a custom logging application that separated active work from unattended solver execution. Participant expertise and AI-assistant use are summarized in **Supplementary Note 7**. Participants were permitted, but not required, to use general-purpose AI coding assistants; in practice the three novices used one continuously, one participant used one for two sub-steps, and the domain expert used none. Because expertise and AI use were not independent in this cohort, the reported active working times reflect each participant's self-selected workflow rather than a controlled comparison between AI-assisted and unassisted work. All submissions were scored by an independent expert, blinded to participant identity, against a predefined rubric (**Supplementary Notes 8 and 9**).

Two-time measures were recorded for every participant using the logging application (**Supplementary Note 6**): *active working time*, defined as time spent actively operating the software, writing scripts, or analyzing results, and *wall-clock time*, which additionally includes unattended solver execution and idle periods. All human times reported in the main text and Fig. 5 are active working times. The same definition was applied to AIDE: its reported time (181 s for the inverse-design task) comprises LLM reasoning and orchestration only, with Abaqus solver execution proceeding unattended and excluded from the active-time comparison for both humans and AIDE. The four-hour minimum-time requirement in the participant instructions (**Supplementary Note 6**) applied only to participants who chose to discontinue a task and submit partial results; it did not constrain participants who completed a task, and no participant discontinued either task.

## Ethics statement

The human benchmark study was approved by the Harvard University-Area Committee on the Use of Human Subjects (protocol IRB26-1076). All participants provided informed consent before taking part. Participation was voluntary, and all data were collected and analyzed in de-identified form.

## Statistics

Data are presented as mean ± s.e.m. (Figs. 2b,d and 5e,f,h,i) or mean ± s.d. (Figs. 2c and 3e); n values are given in the figure legends. For the human benchmark (Fig. 5e,f,h,i), groups with $n \geq 2$ were compared using a two-sided Welch’s t-test, and a group was compared against a single-valued group (AIDE, or the single inverse-task expert) using a two-sided one-sample t-test; comparisons between two single-valued groups were not tested (n/a). No correction for multiple comparisons was applied. $P < 0.05$ was considered significant.

# 5. Data availability

The data that support the findings of this study are available from the corresponding authors on reasonable request. Source data are provided with this paper.

## 6. Code availability

All software code for AIDE, including the LangGraph orchestration framework, memory management system, RAG implementation, Abaqus integration, and Streamlit interface, will be made publicly available at the time of publication and maintained at https://github.com/LyricGu/AIDE.

## Acknowledgements

We acknowledge support from NIH/NLM 5R01LM014465 (J. Liu) and NSF EFRI-2422348 (J. Liu and N. Lu).

## Author contributions

X. Lin, Z. Wang, N. Lu and J. Liu conceived the idea. L. Gu, Z. Wang and X. Lin developed the AIDE framework. X. Lin fabricated the samples and H. Yang performed the mechanical tests. Y. Zhang and N. Li assisted in developing the AIDE code. X. Lin, Z. Wang, L. Gu, A. V. Papazov, X. Feng, Y. Xu, and S. Qiu benchmarked AIDE. All authors contributed to critical discussions and provided input on the methods, figures and manuscript. N. Lu and J. Liu supervised the study.

## Competing interests

J. Liu is a cofounder and scientific advisor of Axoft, Elastro, AIScientists Inc. and NanoRhythmics LLC. The remaining authors declare no competing interests.

## Additional information

Correspondence and requests for materials should be addressed to Nanshu Lu and Jia Liu.

# Figures and figure legends

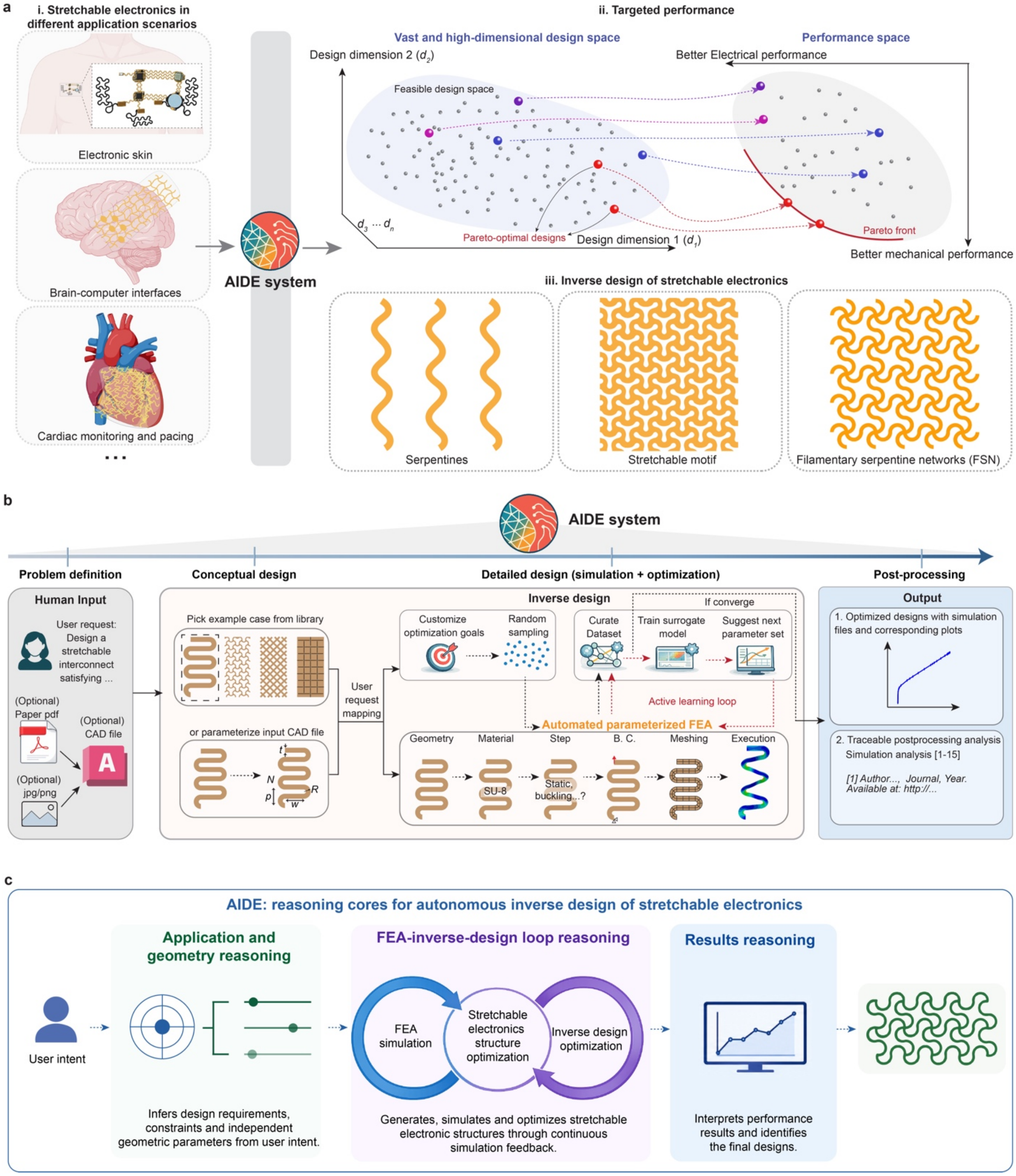

**Fig. 1 | AIDE: An agentic framework for end-to-end mechanical design of stretchable electronics. a, Design landscape:** stretchable electronics design involves navigating trade-offs between mechanical and electrical performance across a broad design space. **b, System workflow:** user-provided CAD inputs are translated into parameterized files, whereas uploaded papers or images are first converted to CAD files. These files are then iteratively optimized through an inverse-design loop executed by the agent servers (for example, the Supervisor Agent and

Geometry Agent). **c, Reasoning cores of AIDE:** application and geometry reasoning infers design requirements, constraints and independent geometric parameters from user intent; FEA–inverse-design loop reasoning generates, simulates and optimizes structures through continuous simulation feedback; and results reasoning interprets performance and identifies the final designs.

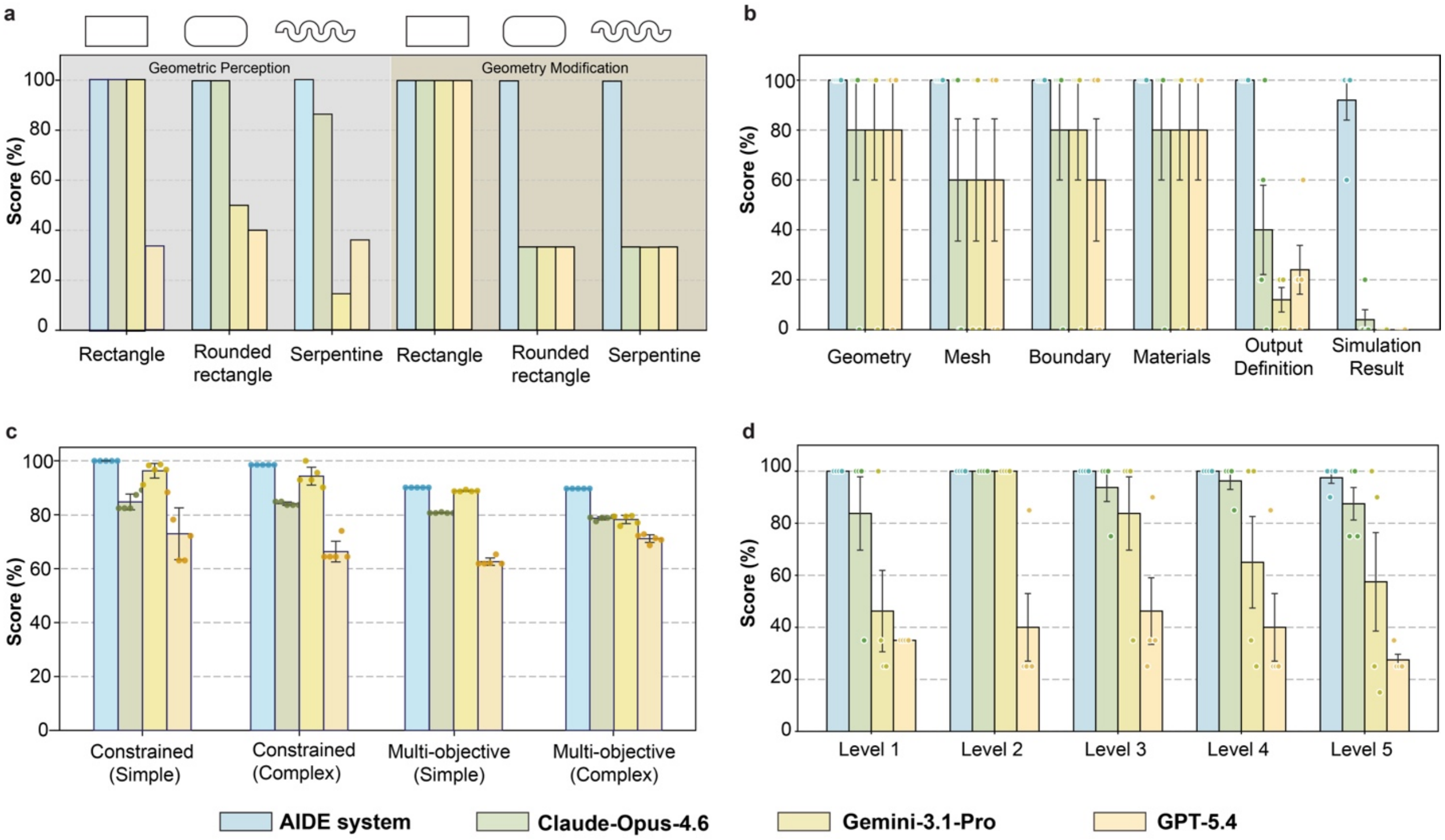

**Fig. 2 | Benchmark of AIDE sub-agents against commercial multimodal LLMs. a,** Geometry Agent benchmark. AIDE was evaluated on geometry perception and geometry modification across representative CAD geometries. Scores represent the percentage of predefined geometric constraints and shape criteria satisfied for each task. Single measurements are shown. **b,** Benchmark of the FEA Script Agent and FEA Debug Agent. AIDE achieved consistently higher performance than commercial LLMs across geometry construction, meshing, boundary-condition assignment, material definition, output specification and result extraction. Bars show mean ± s.e.m.; dots indicate individual tasks ($n = 5$ independent tasks per model). **c,** Benchmark of the Inverse Design Loop Agent on constrained and multi-objective optimization tasks with increasing design complexity. AIDE achieved the highest composite score across all benchmark tasks. Bars show mean ± s.d.; dots indicate individual optimization runs ($n = 5$ independent runs per model per task). **d,** Benchmark of the Postprocessing Agent on Abaqus result interpretation. Levels 1–5 represent progressively more complex postprocessing queries, including field visualization, scalar extraction, time-history analysis, derived physical quantities and multi-variable analysis. AIDE consistently outperformed commercial multimodal LLMs across all difficulty levels. Bars show mean ± s.e.m.; dots indicate individual queries ($n = 4$ independent queries per model per level).

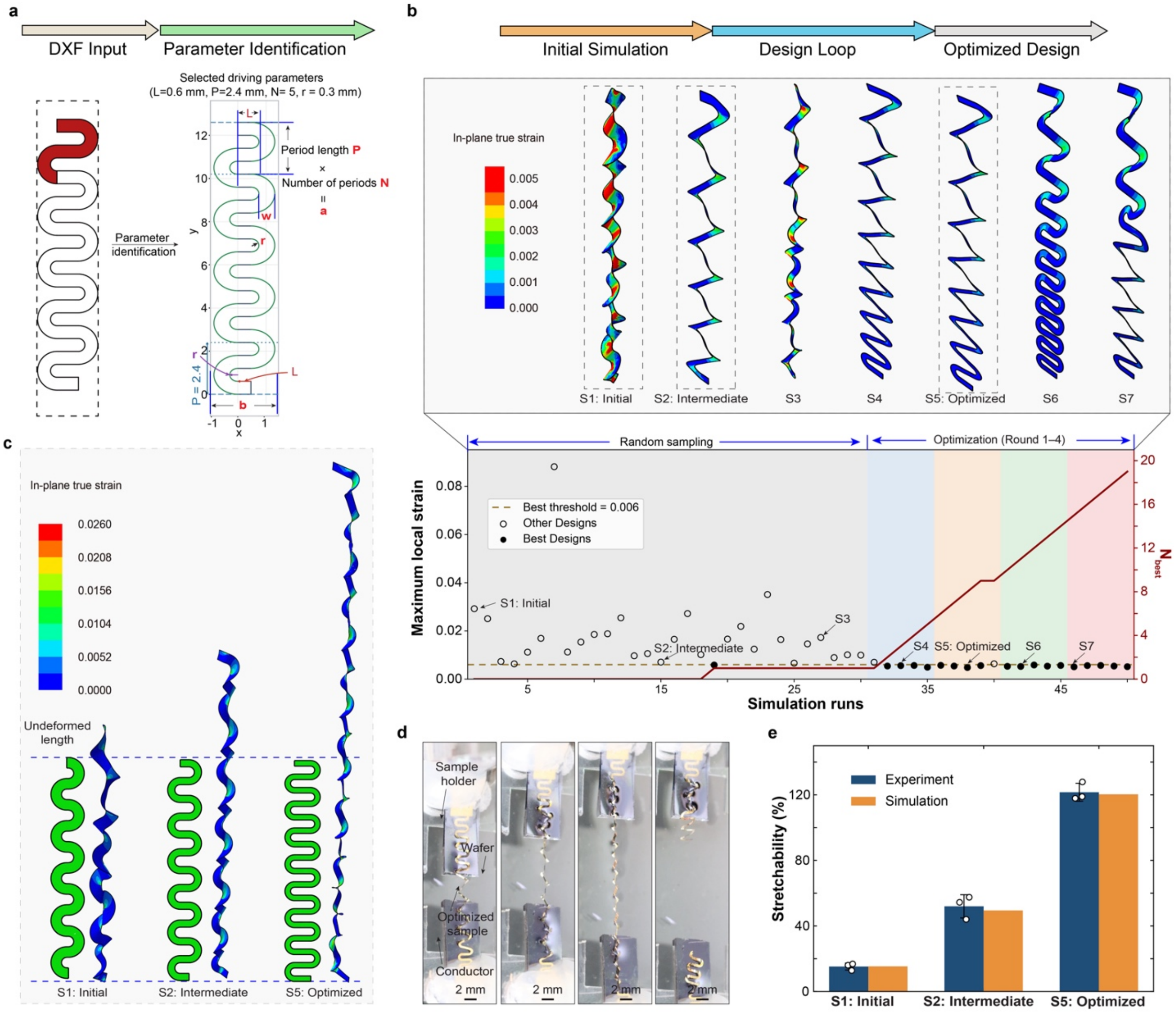

**Fig. 3 | AIDE-facilitated end-to-end inverse-design workflow for optimizing serpentine-shaped stretchable interconnects.** **a**, Starting serpentine shape provided by the user and parameter identification process before the inverse-design loop starts, where geometrical parameters including horizontal line length L, periodic length P, periodic number N, inner arc radius r, trace width w, total length a and total width b are determined. **b**, AIDE-facilitated FEA–inverse-design optimization loop from the initial user-provided design to the optimized design, minimizing the maximum local strain at a prescribed 20% global stretch. The contour shows the maximum principal strains for representative designs during the optimization. The lower panel summarizes the 50-run inverse-design history, where each point represents one simulated design and its maximum local strain at 20% global stretch (random sampling, $n = 30$; active learning, $n = 20$). Filled points denote best designs with $\varepsilon < 0.006$, and the red curve shows the accumulated number of best designs. The upper panel shows corresponding representative designs. **c–e**, Simulation and experimental validation of the optimized serpentine design. **c**, FEA stretchability comparison of initial, intermediate, and optimized serpentine designs at ultimate elongation prior to fracture. **d**, Optical image sequence of the optimized serpentine design during tensile stretching

and failure. **e**, Quantitative comparison between simulated and experimental stretchability for the selected designs. Each dot represents one independently fabricated sample ($n = 3$ per design); bars show mean ± s.d.

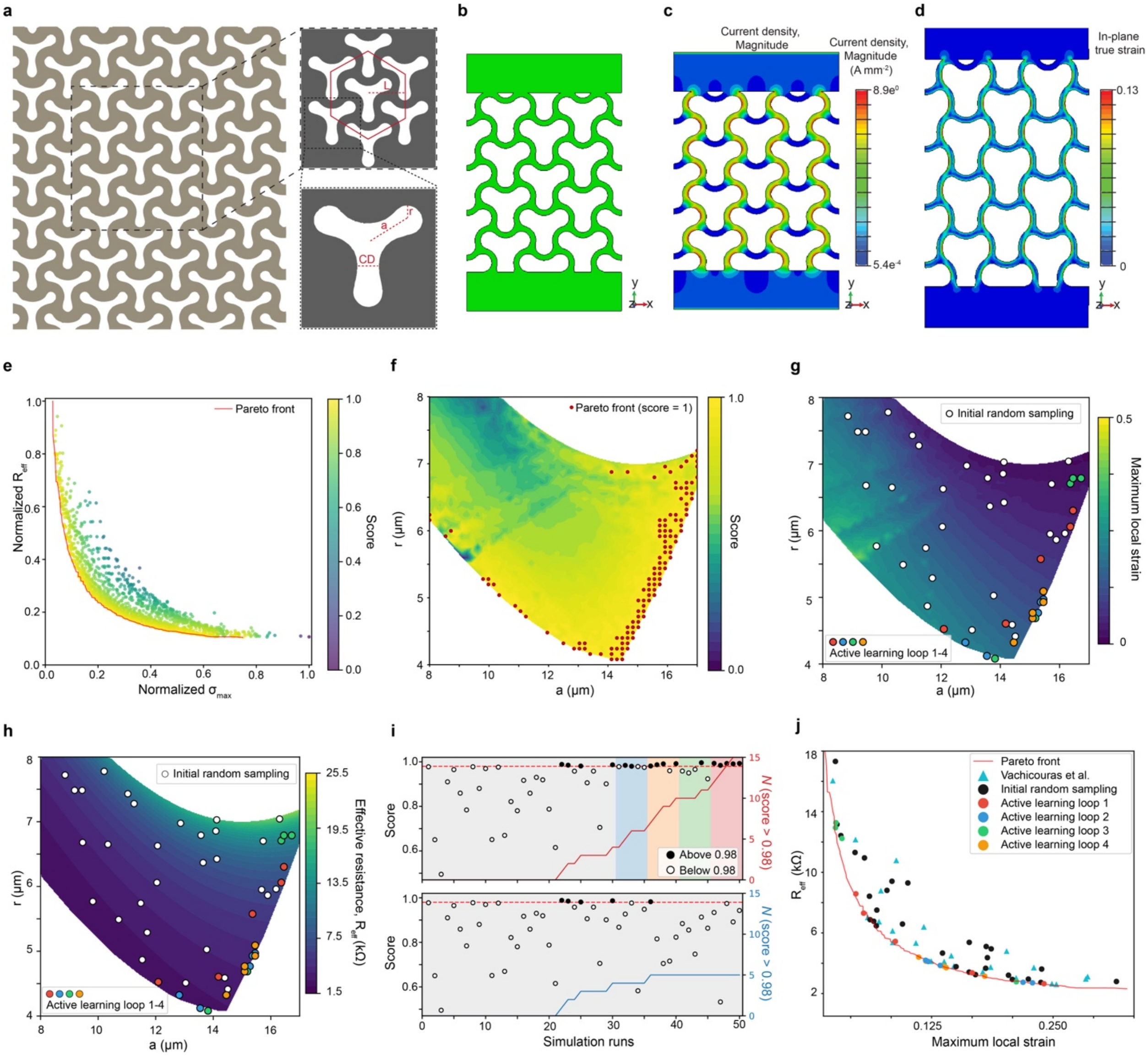

**Fig. 4 | AIDE-facilitated inverse design of stretchable interconnects with motif design, yielding multiple optimized parameter sets. a–d,** Initial motif-based interconnect design and corresponding mechanical and electrical FEA results before AIDE optimization towards a Pareto front of simultaneously low maximum stress and low resistance. **a,** Initial parameterized motif-based interconnect geometry and parameter space defined by the design variables, including the motif characteristic length $a$ and motif radius $r$, subject to a microfabrication critical dimension (CD) > 5 μm and a fixed $L$. **b,** Finite-element model setup with bars on top and bottom used as structure to apply loading. **c,d,** Corresponding initial-design simulation outputs showing spatial distributions of electrical current density and in-plane true strain. **e,f,** Ground-truth design landscape obtained by exhaustive grid sampling for evaluating AIDE optimization performance (n = 1,574 designs, of which 120 are Pareto-optimal). **e,** Grid sampling results on parameter space (normalized effective resistance ($R_{eff}$) versus normalized maximum stress ($\sigma_{max}$)). Each point represents one design and is colored by its design score, which is defined based on the distance to

the Pareto front within the specified target region. **f,** Score landscape projected onto the geometric design space defined by $a$ and $r$, providing the ground-truth optimum region for evaluating the inverse-design results. **g–j,** AIDE end-to-end design results. **g,h,** Surrogate-assisted exploration of the design space, where sampled points from initial random sampling and active learning iterations progressively concentrate in high-performance regions with low maximum local stress and low resistance (random sampling, n = 30; active learning, n = 20). **i,** Optimization trajectory of active learning (upper panel) versus random sampling (lower panel), demonstrating the progressive and efficient improvement of active learning towards the Pareto front (score = 1). j, Optimization trajectory in the performance space, revealing a clear trade-off between electrical and mechanical performance. Compared with the human-designed results[54], AIDE approaches a broader region of the Pareto front more efficiently.

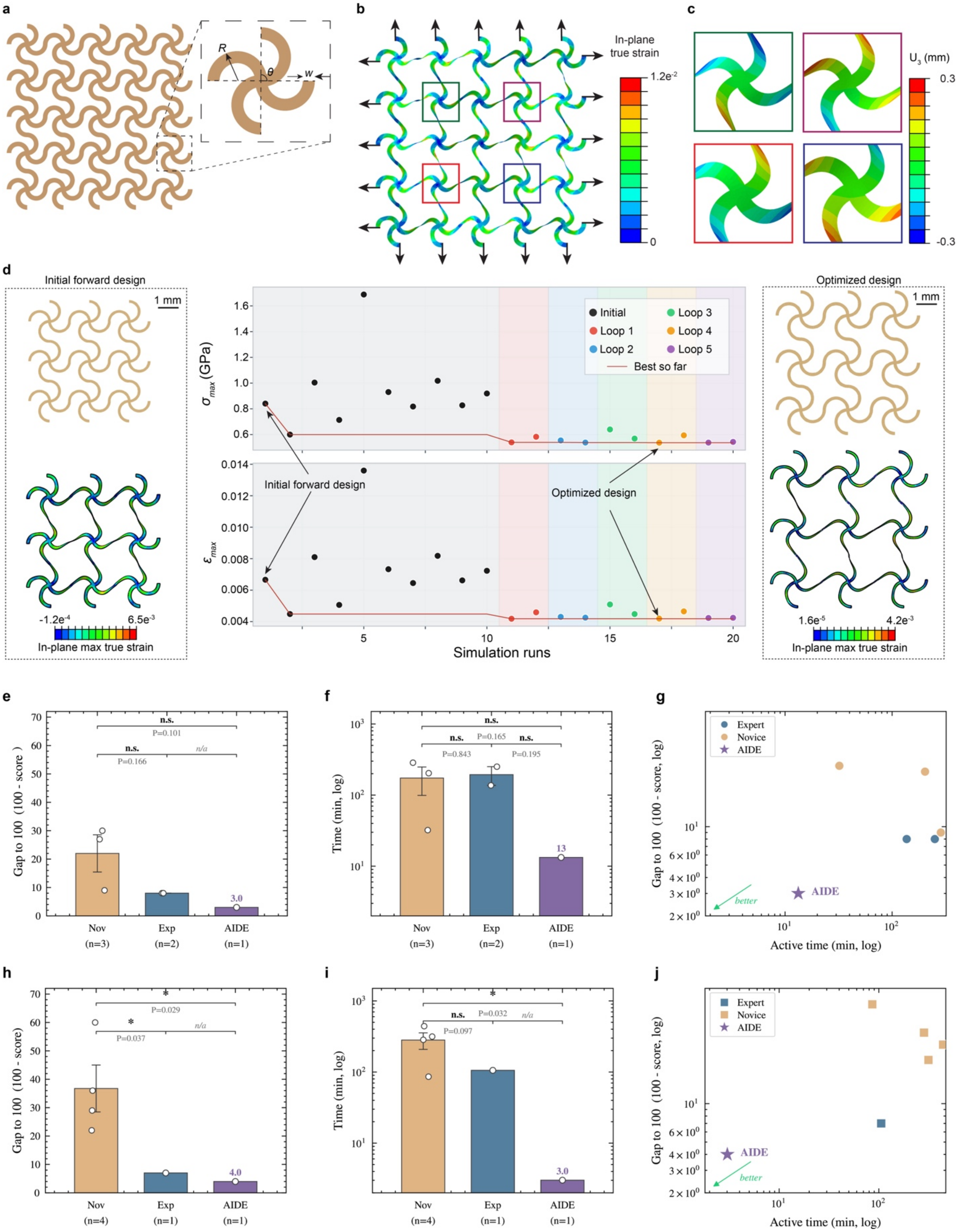

**Fig. 5 | AIDE accelerates forward simulation and inverse design of buckling-dominated 2D filamentary serpentine networks (FSN) while improving design performance. a,** Benchmark

FSN geometry and parameterization of the repeating unit cell, defined by the arc radius R, trace width w, and rotation angle $\theta$. **b,** Distribution of in-plane true strain in the FSN under biaxial stretch. Colored boxes indicate representative unit cells selected for local buckling analysis. **c,** Local out-of-plane displacement ($U_3$) fields of the selected unit cells, revealing multiple symmetry-breaking buckling modes within the same network. **d,** AIDE-guided inverse-design process, showing the evolution of maximum von Mises stress ($\sigma_{max}$) and maximum strain ($\varepsilon_{max}$) over successive optimization stages, together with the initial and optimized FSN geometries and their corresponding deformed configurations under 10% equibiaxial stretch. **e–g,** Time–performance evaluation for the forward-simulation task. **e,** Performance gap, defined as 100 − score, for novice participants, expert participants, and AIDE. **f,** Active time required to complete the forward-simulation task. **g,** Combined time–performance map for forward simulation. **h–j,** Corresponding evaluation for the inverse-design task. **h,** Performance gap of novice participants, expert participants, and AIDE. **i,** Active time required to complete the inverse-design task. **j,** Combined time–performance map for inverse design. In both forward simulation and inverse design, AIDE occupies the lower-left region of the time–performance maps, indicating shorter active time and a smaller performance gap than the human participants. In **e, f, h,** and **i**, bars denote the mean, error bars indicate s.e.m., and individual points represent individual participants or AIDE runs. Statistical comparisons are indicated above the bars; n.s., not significant; n/a, not applicable.

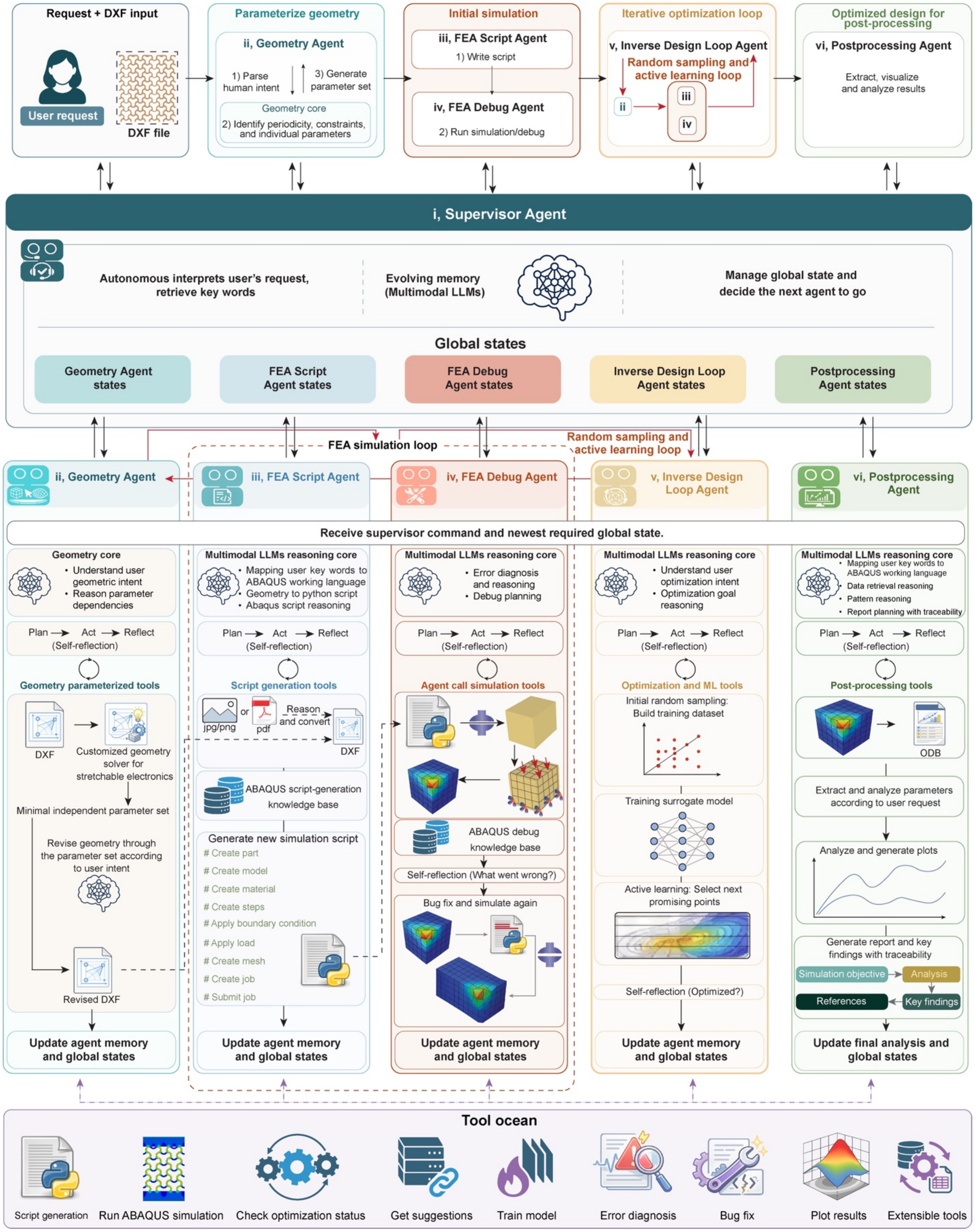

**Extended Data Fig. 1 | AIDE: Autonomous inverse design multi-agent framework of stretchable electronics for geometry parameterization, finite-element simulation, and inverse design optimization.** The workflow begins with a user request and a DXF geometry file. A

Supervisor Agent manages the global state, coordinates task execution, and routes information among specialized agents. The Geometry Agent parses the DXF file, identifies periodicity, geometric constraints, and independent design parameters, and generates a parameterized representation of the structure. The FEA Script Agent converts geometric parameters and simulation requirements into finite-element scripts. The FEA Debug Agent performs simulations, diagnoses execution failures, and iteratively revises scripts when necessary. The Inverse Design Loop Agent explores the design space through iterative optimization, combining random sampling, surrogate-model training, and active learning to identify improved design candidates. The Postprocessing Agent extracts simulation outputs, computes user-defined metrics, generates visualizations, and summarizes key results. Throughout the workflow, agent-specific states and intermediate outputs are stored in the global state, enabling coordinated execution across geometry generation, simulation, optimization, and analysis stages.

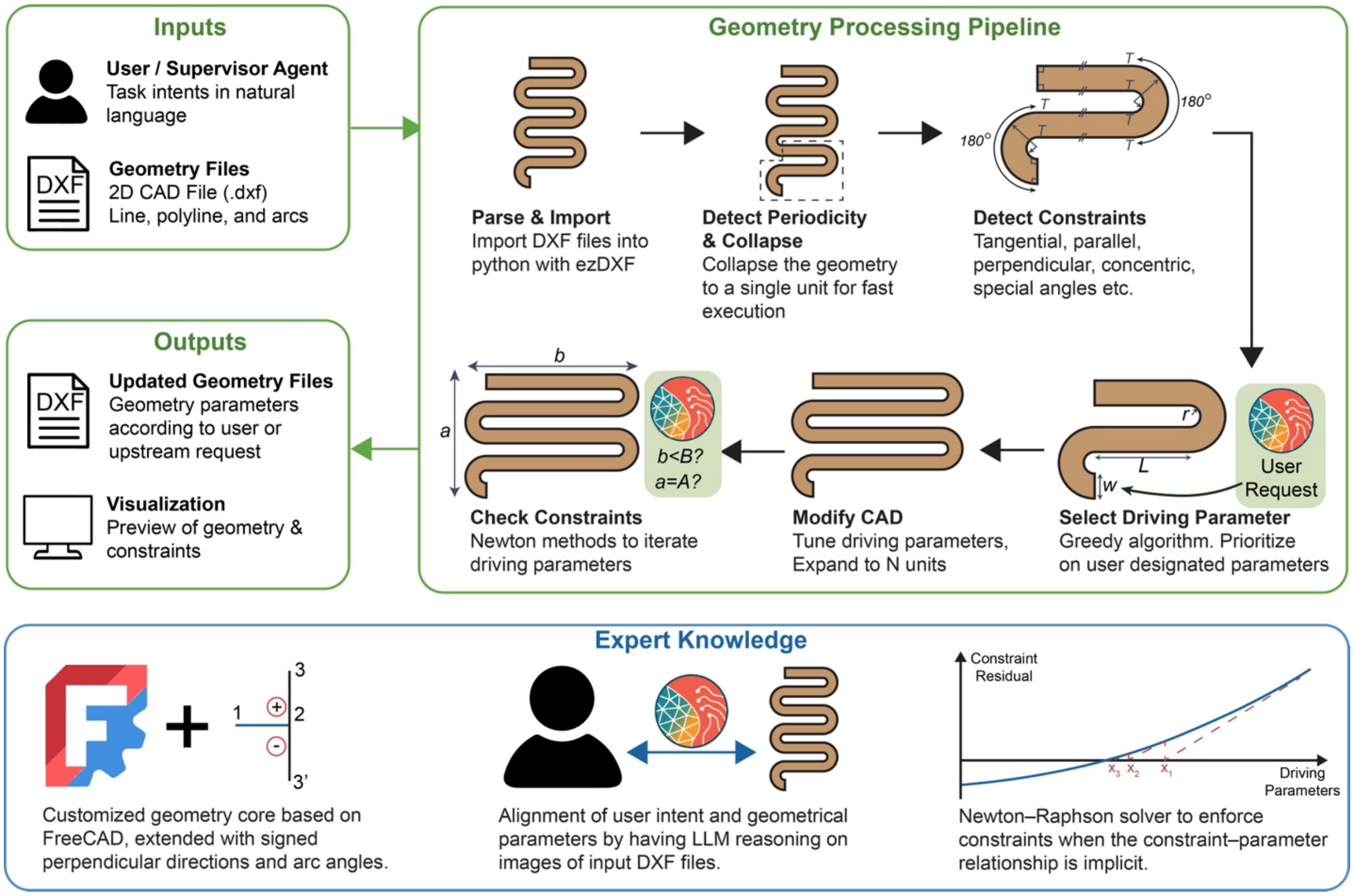

**Extended Data Fig. 2 | Geometry core for constraint-aware structural representation.** The geometry core converts raw geometric inputs into a constraint-aware parametric representation for downstream modification and visualization. Structural features such as orthogonality, closure, and periodicity are extracted and encoded as explicit constraints, enabling consistent geometry modification and generation. Expert knowledge—including a customized geometry core, alignment with user intent, and a Newton–Raphson solver—ensures that the Geometry Agent remains robust and faithfully follows user-specified requirements.

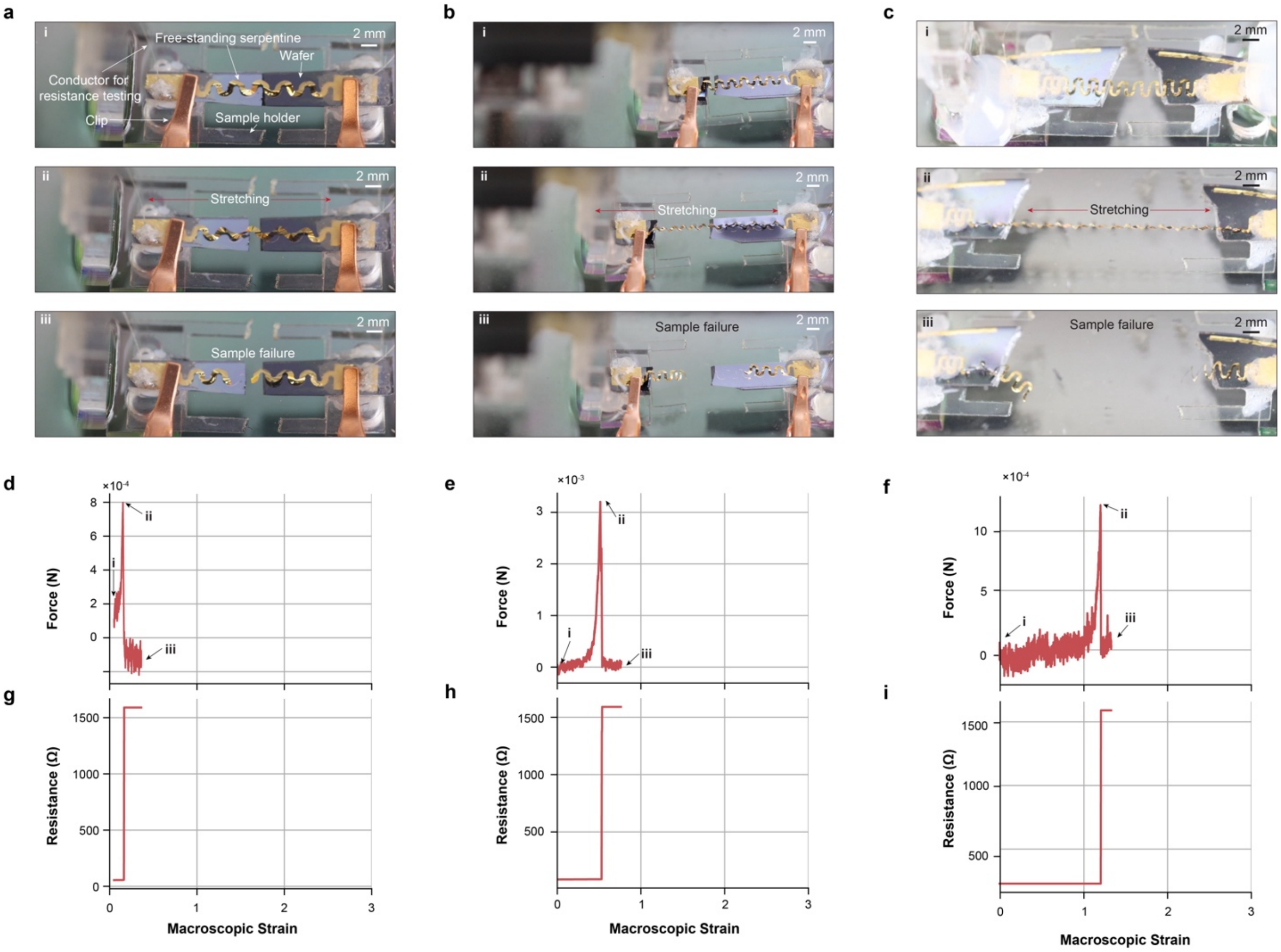

**Extended Data Fig. 3 | Experimental validation of initial, intermediate, and optimized serpentine interconnect designs from AIDE optimization. a-c**, Optical image sequences of the **(a) initial**, **(b) intermediate**, and **(c) optimized** serpentine interconnects during tensile testing. For each design, images show the undeformed state (**i**), the maximum stretch immediately prior to failure (**ii**), and the fractured state (**iii**). **d–f,** Corresponding force–strain curves obtained during stretching. **g–i,** Electrical resistance measured simultaneously as a function of macroscopic strain.

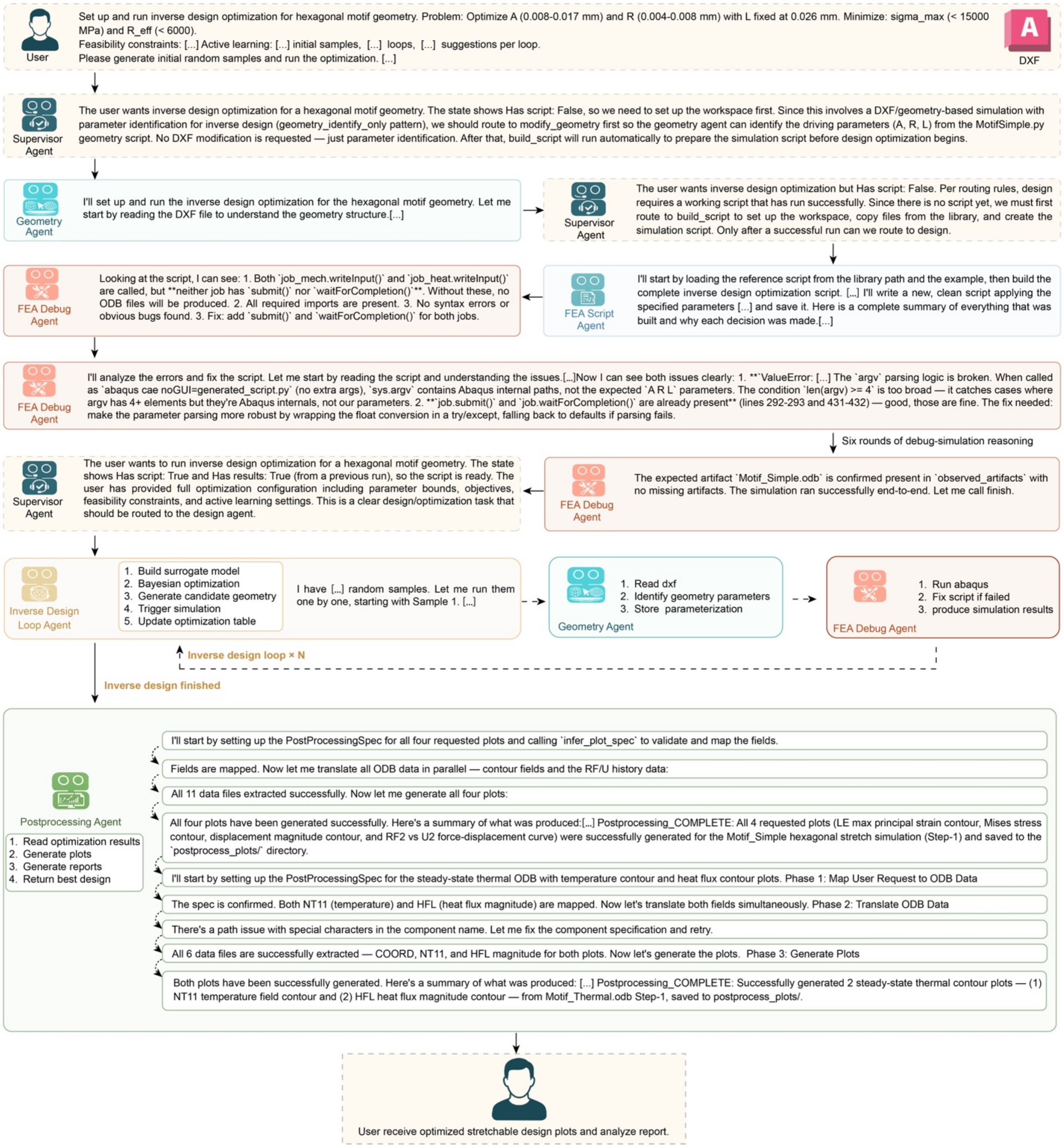

**Extended Data Fig. 4 | Multi-agent reasoning workflow during inverse design optimization of a stretchable hexagonal motif.** A representative reasoning workflow showing how the Supervisor Agent coordinates specialized agents during inverse design optimization.

# Supplementary information

The supplementary information document contains **Supplementary Figs. 1–6 and Supplementary Notes 1–9. Supplementary Videos 1–3** are provided as separate files.

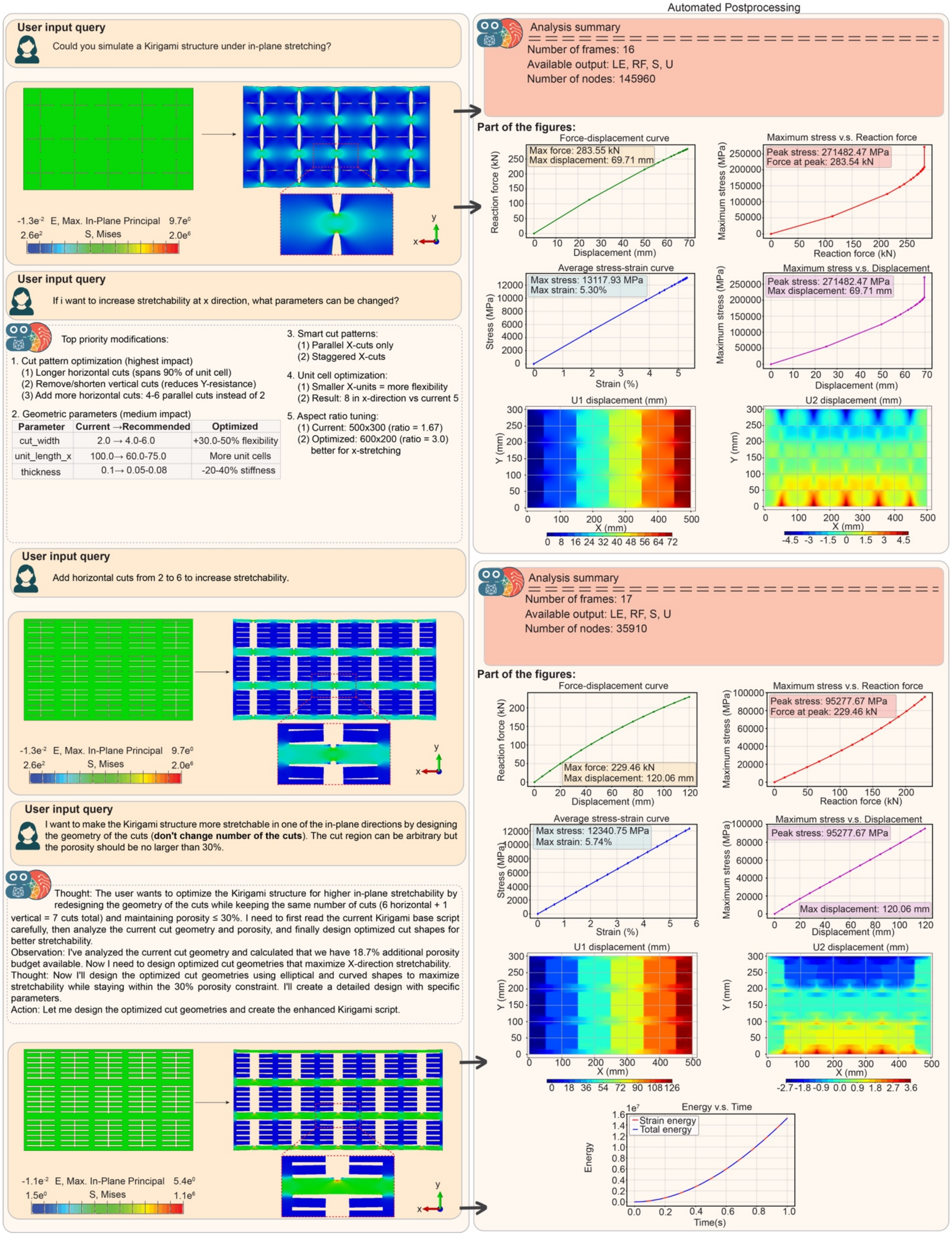

**Supplementary Fig. 1 | Postprocessing of kirigami-inspired structures under in-plane stretching.** AIDE autonomously generates, simulates, and refines kirigami cut patterns for

enhanced in-plane stretchability. Starting from natural-language user queries, the agent creates Abaqus simulation models, evaluates deformation and stress distributions, and returns post-processed results. The first case shows the baseline kirigami structure under in-plane stretching. The second case demonstrates a user-guided modification that increases the number of horizontal cuts to improve stretchability. The third case shows an agent-guided design attempt in which AIDE modifies the cut geometry while maintaining the same number of cuts and approximately the same porosity. The corresponding analysis summaries and simulation outputs illustrate how the agent links design intent, geometric modification, finite-element execution, and mechanical performance evaluation within a single autonomous workflow. The kirigami model is an idealized linear-elastic case for demonstrating the workflow; peak stresses at sharp cut tips reflect idealized stress concentrations rather than physical predictions.

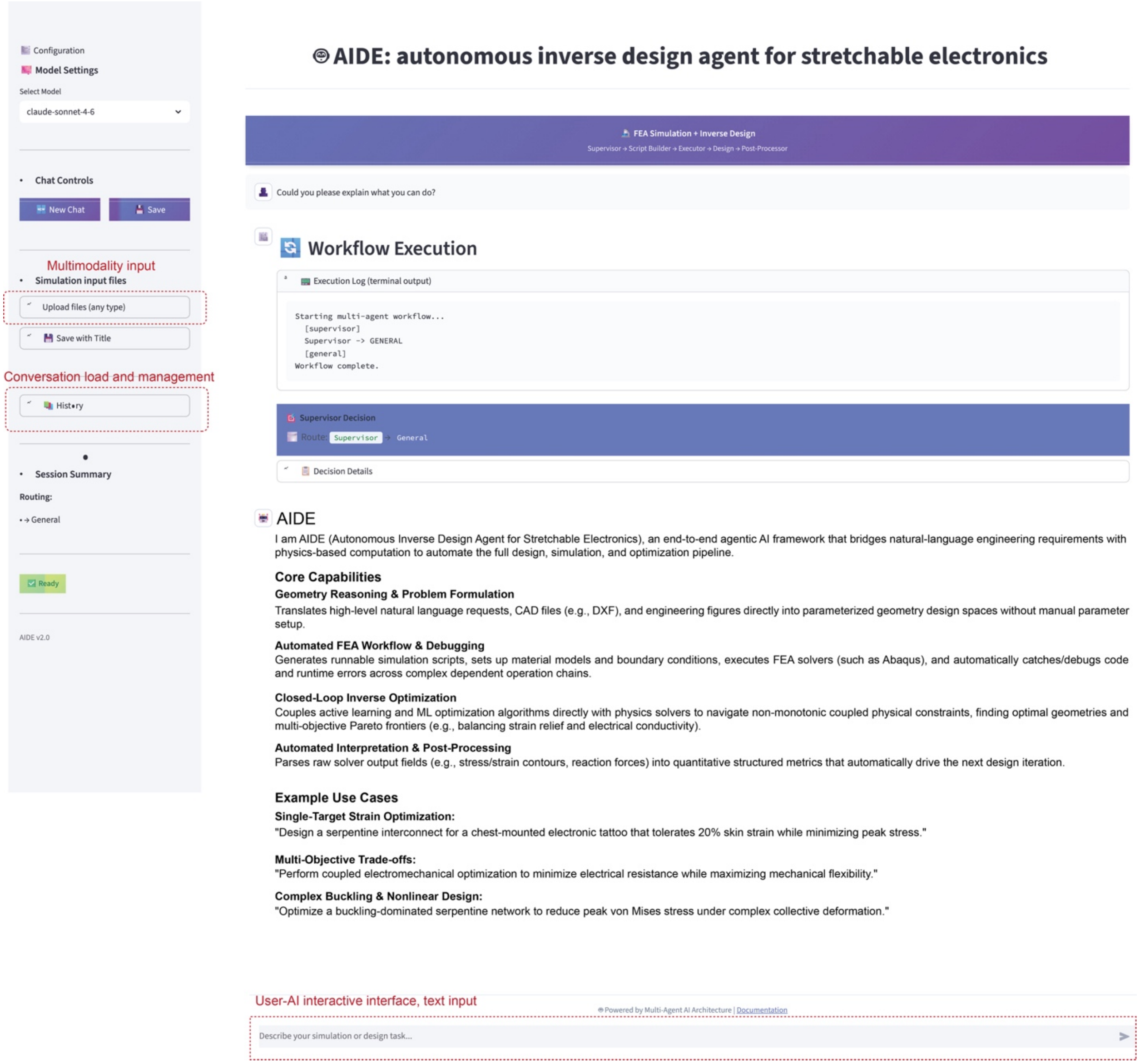

**Supplementary Fig. 2 | User interface of AIDE.** The interface supports natural-language interaction, file upload, workflow execution, and visualization of multi-agent reasoning for FEA-inverse design loop of stretchable electronics.

**AIDE system**

# Finite element analysis of ultra-flexible neural probe under bending loads: A comprehensive bioelectronics design study

## 1. Simulation objective

The primary objective of this finite element analysis was to evaluate the mechanical behavior of an ultra-thin silicon neural probe under bending...Neural probes must exhibit exceptional flexibility to minimize tissue damage while maintaining structural integrity during insertion and long-term implantation [1][2]. The simulation aimed to..

## 2. Model definition

The neural probe was modeled as a three-dimensional cantilever beam with dimensions representative of state-of-the-art flexible neural interfaces. The geometric specifications included a length of 10.0 mm, width of 0.1 mm, and thickness of 0.015 mm (15 μm), resulting in an extreme aspect ratio of 100:1. These dimensions are consistent with ultra-thin neural probes designed for minimal tissue displacement [4][5]. Material properties were defined for single-crystal silicon, commonly used in neural probe[6]. .. The finite element mesh utilized three-dimensional solid elements with an approximate element size of 0.5 mm ...

## 3. Boundary conditions and loading

The simulation employed a cantilever beam configuration...A concentrated downward force of 1 mN (0.001 N) was applied at the free end of the probe, representing insertion forces or tissue interaction loads typical in neural interface applications [3]...

## 4. Finite element modeling approach

The analysis utilized Abaqus/Standard for static linear elastic analysis, employing the Newton-Raphson solution procedure with default convergence criteria. The solver settings included automatic time stepping with a maximum of 100 increments and convergence tolerances of 0.5% for force and 1.0% for displacement residuals. Three-dimensional solid elements (C3D8R - 8-node linear brick elements with reduced integration) were selected... This element type is well-suited for bending problems and avoids shear locking issues common in thin structures [9].

## 5. Engineering analysis and validation

The simulation results demonstrate exceptional agreement with classical cantilever beam theory. Theoretical predictions using the equation $\delta = PL^3/(3EI)$ yielded a tip deflection of [...], matching the FEA results exactly. The second moment of area $I$ = ...

## 6. Conclusions and recommendations

This finite element analysis successfully characterized the mechanical behavior of an ultra-flexible neural probe design... ### Recommendations for Design Optimization:**Large deflection analysis**:... **Insertion strategy development**:... **Buckling stability assessment**:...**Multi-material optimization**:Consider gradient stiffness designs or composite structures to balance flexibility and insertability [5].

### Limitations and Future Work:The current analysis assumed linear elastic behavior... [3][12].

**Supplementary Fig. 3 | Automated traceable simulation reports.**

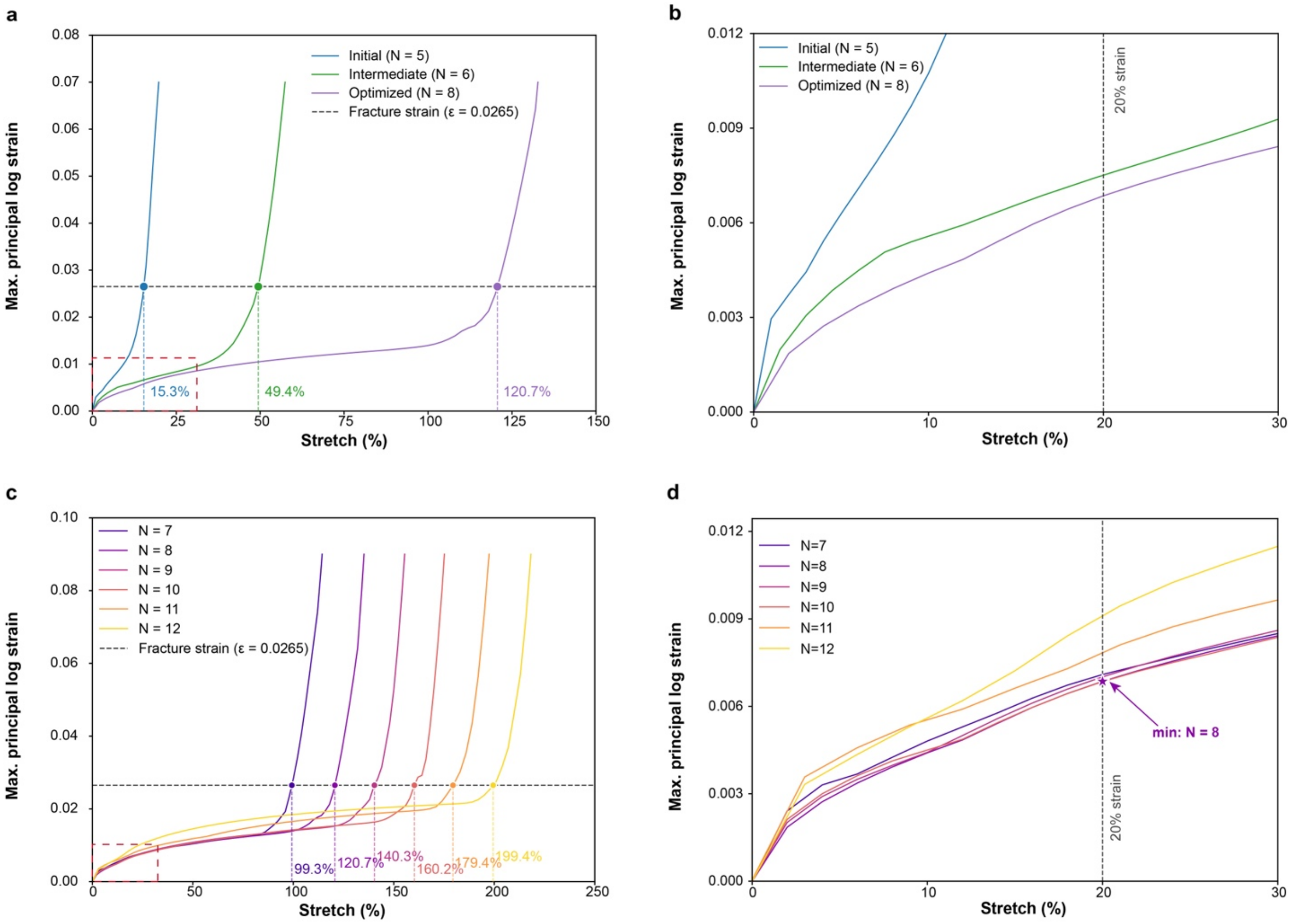

**Supplementary Fig. 4 | Simulation results for fracture stretch and the effect of period number in serpentine designs.** **a**, Maximum principal strain as a function of applied stretch for the initial, intermediate, and optimized designs. The fracture stretch of each design is determined from the intersection with the fracture-strain criterion ($\varepsilon = 0.0265$). **b**, Zoomed-in view of (a) up to 30% stretch, showing that the optimized structure has the lowest maximum local strain at 20% stretch. **c**, Maximum principal strain as a function of applied stretch for serpentine designs with different period numbers ($N$ = 7-12) under the largest overall breadth and smallest trace width conditions. The fracture stretch for each case is extracted using the same fracture-strain criterion. **d**, Zoomed-in view of (c). The design with $N = 8$ produces the lowest local strain at the target deformation, explaining why the AIDE-selected optimized design is not simply the geometry with the largest number of periods.

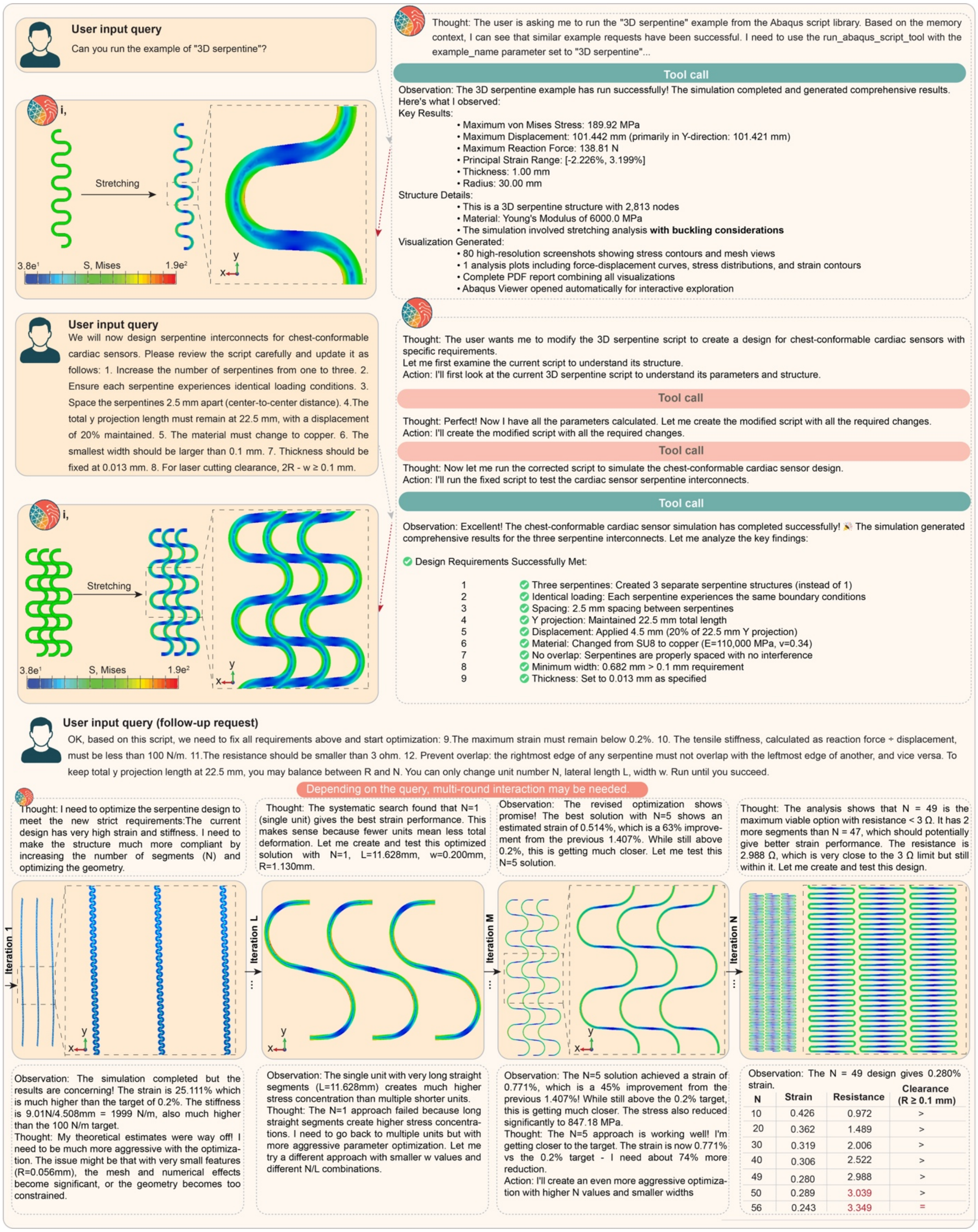

| N | Strain | Resistance | Clearance (R ≥ 0.1 mm) |
|---|---|---|---|
| 10 | 0.426 | 0.972 | > |
| 20 | 0.362 | 1.489 | > |
| 30 | 0.319 | 2.006 | > |
| 40 | 0.306 | 2.522 | > |
| 49 | 0.280 | 2.988 | > |
| 50 | 0.289 | 3.039 | > |
| 56 | 0.243 | 3.349 | = |

**Supplementary Fig. 5 | Human–AI collaborative optimization of serpentine stretchable electronics using AIDE.** This example demonstrates the human-in-the-loop design capability of AIDE without autonomous inverse-design optimization. Through iterative user–agent interaction and reasoning-driven optimization, the maximum strain is progressively reduced but does not

reach the user-specified target (best design: 0.280% maximum strain), illustrating the less consistent and less efficient exploration obtained without the Inverse Design Loop Agent.

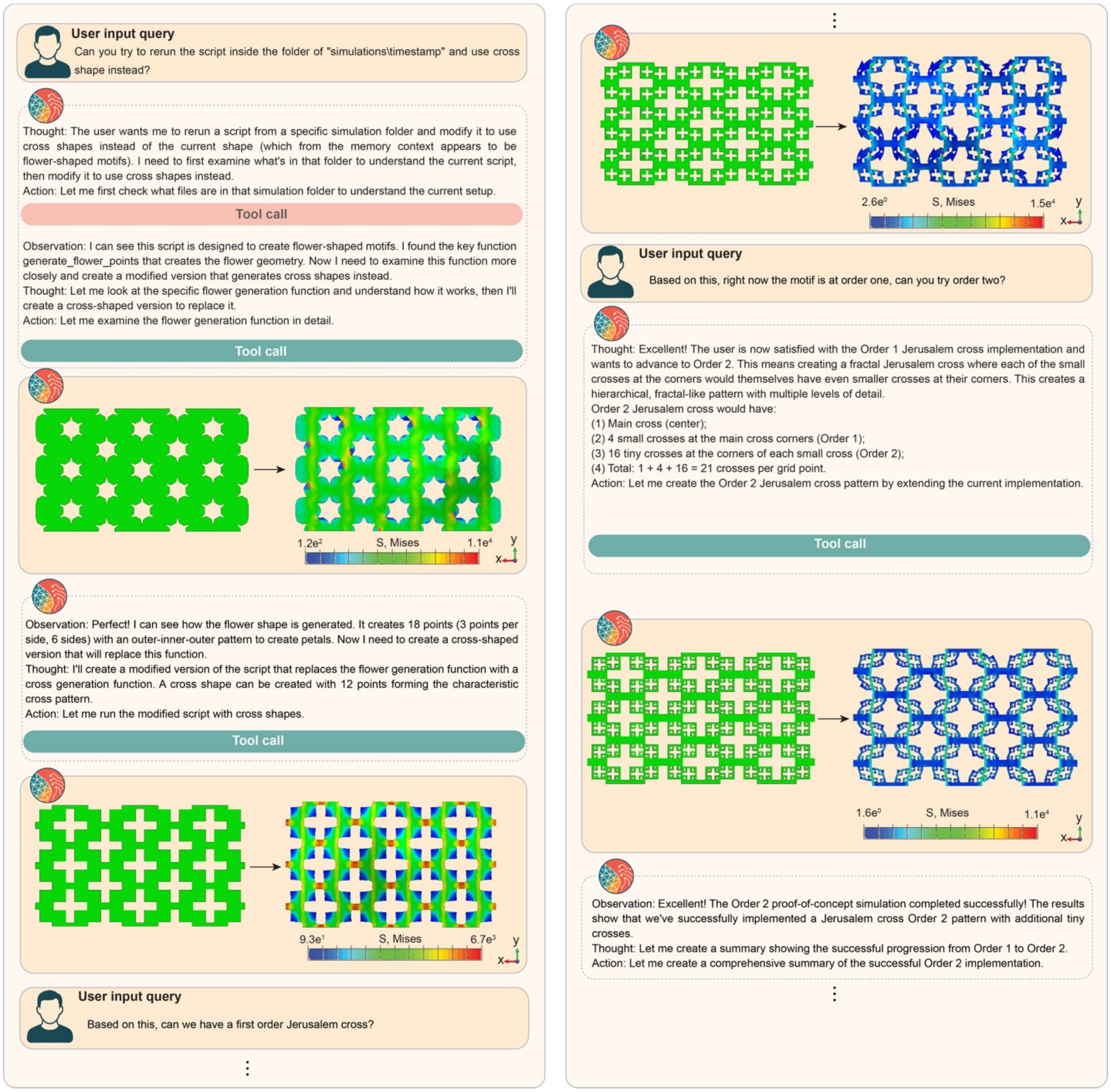

**Supplementary Fig. 6 | Conceptual design of fractal-inspired geometries by AIDE.** Starting from an existing flower-motif simulation script, AIDE follows step-by-step natural-language requests to replace the motif with cross shapes and then to construct first- and second-order Jerusalem cross geometries, modifying the geometry-generation function, generating Abaqus scripts and running the simulations. Colour maps show the von Mises stress distributions of the resulting structures.

# Supplementary Note 1 | Description rubrics for Geometry Agent benchmark.

## Accuracy

- 1 (Poor): The answer contains multiple critical errors that affect the overall understanding of the current step.
- 2 (Fair): The answer contains 1-2 critical errors.
- 3 (Average): The answer is mostly accurate but contains several minor errors that do not affect the overall understanding of the current step.
- 4 (Good): The answer is accurate except for only 1-2 minor errors.
- 5 (Excellent): The answer is accurate.

## Completeness

- 1 (Poor): The answer lacks critical information required to form a complete understanding of the current step.
- 2 (Fair): The answer omits 1 – 2 pieces of critical information.
- 3 (Average): The answer lacks minor details that do not affect the complete understanding of the current step.
- 4 (Good): The answer is thorough except for 1-2 minor details.

5 (Excellent): The answer is comprehensive.

# Supplementary Note 2 | Description rubrics for benchmark of FEA Script Agent and FEA Debug Agent.

## Accuracy

- 0 (Failed): The step is missing, could not be executed, or produced no usable output.
- 1 (Poor): The answer contains multiple critical errors that affect the overall understanding of the current step.
- 2 (Fair): The answer contains 1-2 critical errors.
- 3 (Average): The answer is mostly accurate but contains several minor errors that do not affect the overall understanding of the current step.
- 4 (Good): The answer is accurate except for only 1-2 minor errors.
- 5 (Excellent): The answer is accurate.

## Completeness

- 0 (Failed): The step is missing, could not be executed, or produced no usable output.
- 1 (Poor): The answer lacks critical information required to form a complete understanding of the current step.
- 2 (Fair): The answer omits 1 – 2 pieces of critical information.
- 3 (Average): The answer lacks minor details that do not affect the complete understanding of the current step.
- 4 (Good): The answer is thorough except for 1-2 minor details.

5 (Excellent): The answer is comprehensive.

# Supplementary Note 3 | Description rubrics for benchmark of Inverse Design Loop Agent.

| Score | Optimization Performance |
| --- | --- |
| **1: Poor** | No meaningful improvement over random search |
| **2: Fair** | Finds some valid designs but weak improvement |
| **3: Average** | Moderate improvement with several suboptimal choices |
| **4: Good** | Strong improvement or good Pareto coverage |
| **5: Excellent** | Near-optimal result or strong Pareto-front coverage |

# Supplementary Note 4 | Description rubrics for benchmark of Postprocessing Agent.

| Score | Accuracy | Completeness |
| --- | --- | --- |
| 1: Poor | Multiple critical errors affecting understanding | Missing critical information needed for understanding |
| 2: Fair | One or two critical errors | Missing one or two critical pieces of information |
| 3: Average | Mostly accurate, with several minor errors | Missing minor details that do not affect overall understanding |
| 4: Good | Accurate except for one or two minor errors | Thorough except for one or two minor details |
| 5: Excellent | Accurate | Comprehensive |

## Supplementary Note 5 | AIDE Optimization results analysis of serpentine stretchable electronic optimization task.

In the serpentine interconnect optimization task, AIDE optimized the maximum local strain at a prescribed global stretch of 20%, rather than directly maximizing fracture stretch. The prescribed 20% stretch represents a representative functional deformation regime for wearable and skin-mounted electronics, where interconnects are expected to operate repeatedly without accumulating excessive local mechanical damage. Minimizing the maximum local strain under this operating condition therefore provides a direct measure of mechanical reliability during normal device use.

Fracture stretch was evaluated only after optimization as an independent validation metric. It was defined as the global stretch at which the simulated maximum principal strain first reached the fracture criterion of SU-8 ($\varepsilon = 0.0265$). Based on the strain–stretch curves, the predicted fracture stretches of the initial, intermediate, and optimized designs were 15.3%, 49.4%, and 120.7%, respectively (**Supplementary Fig. 4a**). Although fracture stretch was not the optimization objective, the optimized design also exhibited substantially improved ultimate stretchability. Consistent with the optimization objective, the enlarged comparison at the prescribed 20% stretch shows that the optimized design possesses the lowest maximum local strain among the three representative designs (**Supplementary Fig. 4b**).

The period-number analysis further demonstrates that minimizing local strain and maximizing fracture stretch are distinct optimization objectives. Under the largest overall breadth and smallest trace-width conditions, increasing the number of serpentine periods generally increases fracture stretch because the longer interconnect path accommodates greater global elongation before reaching the fracture criterion (**Supplementary Fig. 4c**). In contrast, the maximum local strain at 20% stretch exhibits a non-monotonic dependence on period number. Among the tested geometries, the design with $N = 8$ achieves the lowest maximum local strain at 20% stretch, whereas designs with larger $N$ values exhibit higher fracture stretches (**Supplementary Fig. 4d**). Therefore, the geometry with the greatest ultimate stretchability is not necessarily the geometry that minimizes local strain under the intended operating condition.

Together, these results distinguish the optimization objective from the validation metric. AIDE selected the serpentine geometry by minimizing the maximum local strain at a prescribed functional stretch, whereas fracture stretch was evaluated subsequently to assess ultimate mechanical robustness. The optimized design therefore reflects an engineering trade-off that prioritizes low-strain operation under functional loading while simultaneously improving stretchability before fracture.

# Supplementary Note 6 | Time-performance Instruction Sheet and Detailed Task Specification.

This note serves as the standardized Time-Performance Instruction Sheet and Detailed Task Specification provided to participants and domain experts during the evaluation experiment. It outlines the experimental background, detailed schedules, time budgets for the two key tasks (Forward Simulation Setup and Inverse Design Execution), basic guidelines/compliance rules (e.g., AI/tool permissions, minimum working hours), and step-by-step instructions for using the custom floating logging app (AIDE Time Tracker) to capture human active time versus computational waiting time precisely.

Document 1: Participant Instruction Sheet

## 1. Overview & Objectives

You are participating in a time-performance experiment designed to evaluate engineering workflow efficiency. The objective is to complete two sequential tasks in stretchable serpentine interconnect design: a **Forward Simulation Setup** and an **Inverse Design Execution**. Your performance and workflow timeline will be compared against other subjects and an automated design framework.

## 2. Schedule & Time Budgets

The experiment takes place in a unified computing environment. Please budget your active focus according to the recommended durations below:

- **Task 1: Forward Simulation Setup**
  - *Time Budget*: 4–6 hours.
  - *Core Goal*: Build a complete, numerically stable finite element model.
- **Task 2: Inverse Design Execution**
  - *Time Budget*: 8–10 hours.
  - *Core Goal*: Conduct iterative forward simulation to improve geometry and match target performance.

## 3. Workflow Logger Software Guide

To precisely track active working time versus computational waiting time, you must use the provided floating logging GUI throughout the entire experiment.

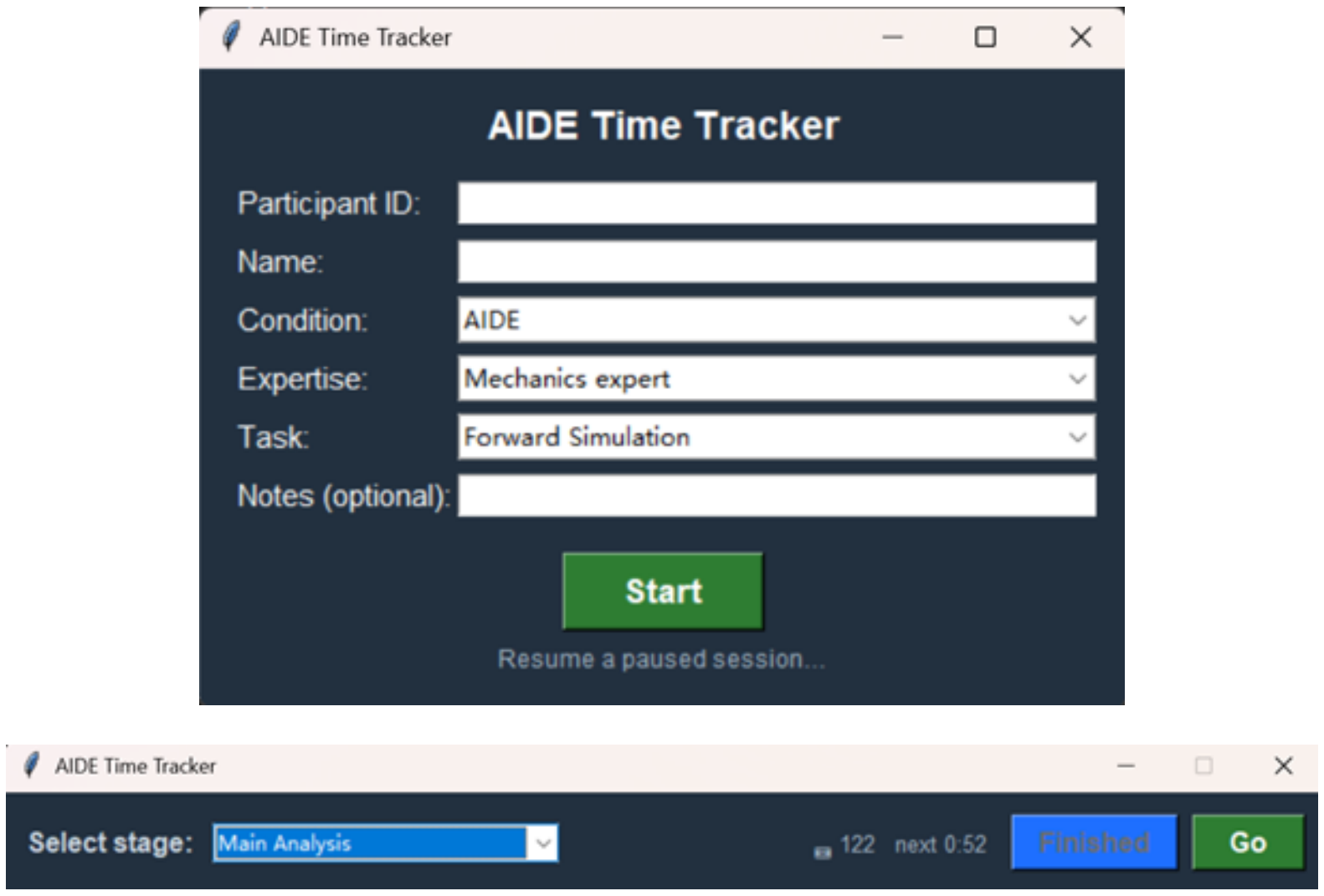

*Timing App*

Logging Instructions:

1. **Task Initialization**: Enter your assigned **Participant ID** and **Name**, and select the appropriate **Condition**, **Expertise**, and **Task** from the dropdown menus. You may also enter optional notes. Click **Start** to begin the tracking session.
2. **Resuming a Session**: If a previous session was paused or interrupted, click **Resume a paused session...** and select the corresponding session instead of starting a new one.
3. **Stage Selection and Tracking**:
   - Select the stage you are about to work on from the **Select stage** dropdown menu.
   - Click **Go** immediately before beginning work on the selected stage.
   - When the stage is complete, stop the active timer before selecting and starting the next stage.
4. **Task Completion**: After completing all required stages, click **Finished** to end the tracking session and finalize the time log.

## 4. Ground Rules & Compliance

- **AI & Tool Permission**: You are fully permitted and encouraged to utilize external AI assistants (e.g., ChatGPT, GitHub Copilot) and any other auxiliary tools to enhance your workflow and design efficiency.
- **Software Scripting**: Scripting (e.g., Python automated routines) is fully optional. You are completely free to utilize the standard graphical user interface (GUI) or manual model manipulation if it aligns with your standard workflow efficiency.
- **Task Persistence**: If you run into severe convergence roadblocks or model complications, you are expected to persist and continue working until the full task time limit expires before submitting partial files and troubleshooting notes.
- **Minimum time**: If you are unable to complete a task and decide to discontinue further attempts, you must have spent at least four hours on the forward-simulation task and at least four hours on the inverse-design task. Partial results may only be submitted after these minimum time requirements have been met.
- **Inverse-Design Input File**: Before the inverse-design task begins, a validated Abaqus .inp file will be provided; however, the corresponding CAD file will not be provided. You may either use the provided .inp file or continue with the model produced during your own forward-simulation task. You may use your own forward-simulation result even if it is incomplete or incorrect.
- **Automated Optimization Time Logging**: If an automated program or script is used for optimization during the inverse-design stage, the program must include a mechanism for recording and reporting the total elapsed optimization time.

Document 2: Detailed Task Specifications

# 1. Task 1: Forward Simulation Setup

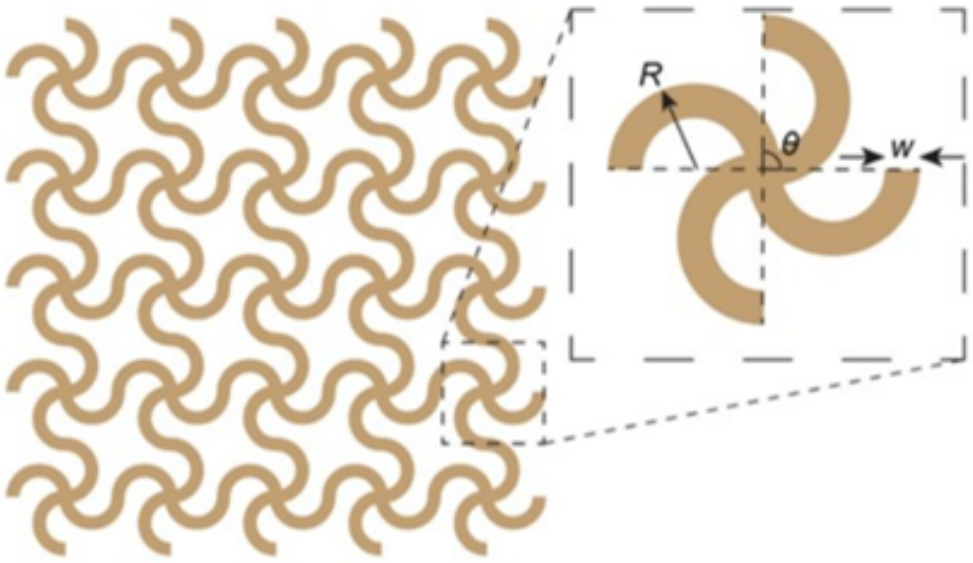

*Network Parameters*

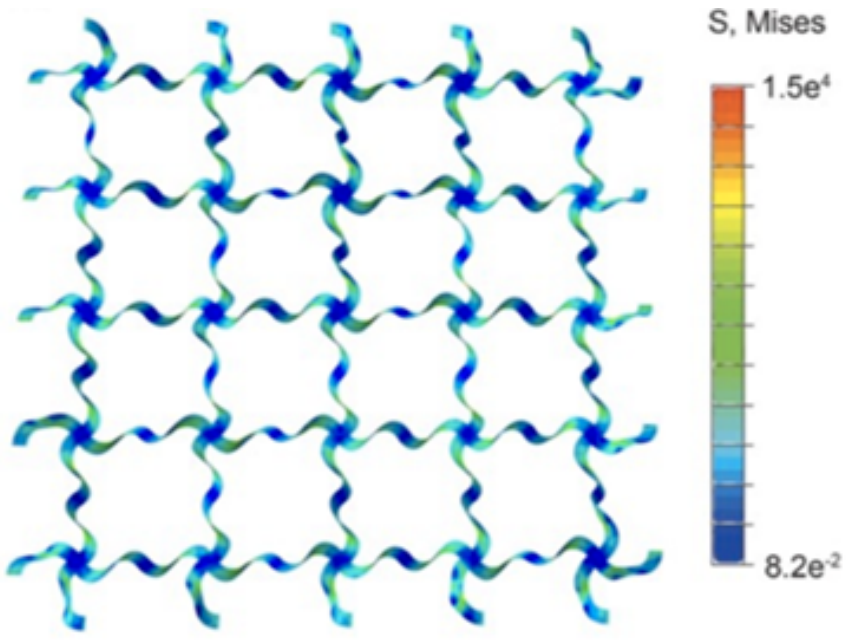

*FEA Analysis*

*Filamentary Serpentine Network Problem*

## 1.1 Detailed Simulation Configurations

The simulation setup is based on the filamentary serpentine network (FSN) topology shown above. The details of the geometry, material properties, and loading conditions are specified below:

- **Geometric Modeling**: The microstructured network follows a horseshoe-like serpentine layout designed to cover a total area of $5 \text{ mm} \times 5 \text{ mm}$. The FSN geometry is parameterized exclusively by two independent variables: the arc radius ($R$) and the trace width ($w$). Crucially, the spatial period (or pitch) of the repeating pattern is not fixed but varies dynamically as a dependent function of these two primary parameters. The out-of-plane thickness of the thin-film structure is kept constant at $5\ \mu\text{m}$.
- **Fabrication Limits**: To adhere to standard micro-machining capabilities and avoid non-physical self-intersections, both the inner arc radius ($R_{\text{in}} = R - w$) and the trace width ($w$) must satisfy a minimum feature size constraint of $20\ \mu\text{m}$ (i.e., $R_{\text{in}} \geq 20\ \mu\text{m}$ and $w \geq 20\ \mu\text{m}$).
- **Material Properties**: The interconnect network is fabricated from copper (Cu). For simplicity, the simulation considers purely elastic deformation (no plastic behavior). The material parameters are specified as follows:
  - Young’s modulus ($E$): $119 \text{ GPa}$
  - Poisson’s Ratio ($\nu$): $0.34$
- **Loading Conditions**: The structural network is subjected to a **biaxial stretch** load. A uniform prescribed tensile displacement is applied along both the horizontal and vertical directions, corresponding to a $10\%$ **global strain** in each axis.
- **Boundary Specifications**: Appropriate boundary conditions (such as symmetric or periodic constraints) must be implemented to correctly replicate the continuous network extension without rigid-body motion.

### 1.2 Time-Tracking Stages for Forward Simulation

The user study monitors and logs the duration spent on the following five operational phases within the forward simulation workflow:

- **Preparation**: Time spent reviewing task specifications, understanding layout constraints, and initializing the workspace environment.
- **Geometry Construction**: Time spent building the serpentine mesh topology, setting up structural layouts, and defining geometric boundaries.
- **Buckling Analysis**: Time spent configuring eigenvalue buckling setups and running preliminary stability analyses to predict out-of-plane deformation.
- **Main Analysis**: Time spent assigning material properties, applying boundary conditions, executing the full FEA solver, and ensuring numerical convergence.
- **Postprocessing & Analysis**: Time spent extracting strain/stress field outputs, visualizing localization zones, and validating the physical correctness of the simulation results.

### 1.3 Evaluation Rubric & Grading Breakdown (Total: 100 Points)

Your final submitted model directory will be evaluated strictly based on the contents of the submitted .cae, .inp, and .odb files:

1. **Geometry & Material Setup**: Checked via .cae/.inp. Verification that serpentine trace geometry (radii, width) and material properties (thickness, constants) are correctly modeled.
2. **Boundary Conditions & Loading**: Checked via .cae/.inp. Verification that the 10% global stretch displacement and constraints are properly applied without rigid body modes.
3. **Mesh & Output Configuration**: Checked via .cae/.inp. Assessment of mesh quality (aspect ratios, refinement) and completeness of field/history output requests.
4. **Simulation Results & Physics**: Checked via .odb. Evaluation of the final frame for realistic von Mises stress, strain distributions, and physically sound deformation modes.

### 1.4 Required Deliverables

Upon completion, compress and upload the following files:

1. [ParticipantID]_forward.cae: The complete pre-processed FEA setup file.
2. [ParticipantID]_forward.inp: Simulation input file
3. [ParticipantID]_forward.odb: Simulation output file.
4. *Optional Work Products*: Any custom setup/post-processing scripts (.py), diagnostic screenshots, or solver logs (.log, .msg, .sta) generated.

## 2. Task 2: Inverse Design & Optimization

### 2.1 Optimization Objective & Parameters

You are required to optimize the initial FSN geometry to achieve the following design objective:

$$\text{Minimize } \sigma_{\max} \text{ or } \epsilon_{\max} \quad \text{(Maximum Global Stress or Strain)}$$

Subject to: $10\% \times 10\%$ prescribed biaxial global stretch, and all geometric constraints.

**Design Variables**: Serpentine arc radius ($R$) and trace width ($w$) only (subject to the limits defined in Task 1, and must satisfy geometric feasibility). The angle $\theta$ is fixed or omitted based on the layout.

**Serpentine Configuration**: The number of **serpentine strips in both horizontal and vertical directions is identical, ranging from 2 to 5**, with corresponding adjustments to the number of periods and period length.

**Constraints**: Fixed terminal spacing, non-overlapping trace boundaries, and minimum manufacturing line-width limits.

**Performance Baseline**: Normalized scores will be calculated relative to a trusted reference solution optimized for the targeted design space.

### 2.2 Time-Tracking Stages for Inverse Design

The experimental software records the time elapsed across the following five technical phases during the inverse optimization process:

- **Preparation**: Time spent defining target performance metrics, establishing design criteria, and structuring the optimization logic.
- **Script Parameterization**: Time spent coding parametric scripts, designating independent variables (radius $R$ and width $w$), and setting geometric search bounds.
- **Forward Model**: Time spent integrating automation scripts with the underlying simulation engine and troubleshooting data-passing interfaces.
- **Main Design Loop Setup**: Time spent configuring optimization algorithms (e.g., parametric sweeps or heuristic loops) to handle iterative simulation feedback.
- **Interpretation & Analysis**: Time spent evaluating the final generated candidates, comparing stress/strain reductions against the baseline layout, and interpreting the optimization trajectory.

### 2.3 Evaluation Rubric & Grading Breakdown (Total: 100 Points)

Your optimization strategy and final design will be evaluated strictly based on the submitted .cae, .inp, .odb, design_parameters.csv, and optional .py files:

1. **Design Space & Boundary Control**: Checked via .cae/.inp. Verification that design variable bounds ($R$, $w$) are properly configured and that the geometry satisfies fabrication rules without mesh self-intersection.
2. **Optimization Strategy:** Checked via optional .py optimization scripts or file generation timestamps. Assessment of the systematic optimization algorithm used to navigate the search space, focusing on its sample efficiency—the rate at which candidate performance improved across successive optimization iterations—rather than computational runtime.

3. **Performance Optimization Metrics**: Checked via final .odb. Evaluation of the achieved reduction in maximum global stress or strain under the $10\%$ biaxial stretch condition relative to the baseline performance.
4. **Verification & Model Integrity**: Checked via the final optimized .cae/.inp/.odb assembly. Verification that the optimized parameters match the final deliverables and solve without numeric crashes.

## 2.4 Required Deliverables

Submit a final optimization folder containing:

1. design_parameters.csv: The structured records containing all explored test parameters alongside the final optimized values for $R$ and $w$.
2. [ParticipantID]_inverse.cae & [ParticipantID]_inverse.inp: The final optimized pre-processed model setup and solver input files.
3. [ParticipantID]_inverse.odb: The final solved output database verifying the minimized stress/strain state under biaxial tension.
4. *Optional Optimization Drivers*: Any parametric optimization driver code, sampling scripts (.py), or automated execution workflows utilized to run and track the optimization stages.

# Supplementary Note 7 | Time-performance participants’ background and AI use.

| Participant | CAD design experience (years) | FEA experience (years) | ML experience (years) | Expertise, task 1 (forward) | Expertise, task 2 (inverse) | AI coding assistant used | Extent of AI assistance |
| --- | --- | --- | --- | --- | --- | --- | --- |
| 1 | 6 | 6 | 4 | Expert | Expert | None | None — entire workflow performed manually |
| 2 | 6 | 0 | 0 | Novice | Novice | GPT-5.6 | Throughout — all stages of both tasks |
| 3 | 7 | 6 | 0 | Expert | Novice | Codex 5.5 | Partial — construction of the periodic geometry and setup of the periodic boundary conditions only; all other stages performed manually |
| 4 | 0 | 0 | 0 | Novice | Novice | Claude Code (Opus 5) | Throughout — all stages of both tasks |
| 5 | 0 | 0 | 0 | Novice | Novice | Codex | Throughout — all stages of both tasks |

Expertise is defined per task. Participant 1 is an expert on both tasks; participant 3 is an expert on the forward simulation task but a novice on the inverse design task; participants 2, 4 and 5 had no prior experience with buckling-driven stretchable-electronics design and are novices on both tasks. No participant had access to AIDE. The three novices (participants 2, 4 and 5) used a general-purpose AI coding assistant continuously, at every stage of both tasks. Participant 3 used one only for two well-defined sub-steps — constructing the periodic unit-cell geometry and imposing the periodic boundary conditions — and performed meshing, buckling analysis, post-processing and design iteration without AI assistance. Participant 1 used no AI assistance at any stage.

## Supplementary Note 8 | Time-performance evaluation expert’s background.

| Primary Field / Specialization | Highest Degree | Current Position / Role | Years of Experience |
| --- | --- | --- | --- |
| Theoretical Mechanics/ Applied Mechanics | PhD | Professor | 9 |

To ensure objectivity and eliminate evaluation bias, all participants' submitted outputs were graded through a blinded evaluation process conducted by an independent domain expert. As detailed in the table above, the expert is a professor specializing in Theoretical and Applied Mechanics, holding a Ph.D. with 9 years of professional experience in the field. The expert evaluated all submissions strictly based on a predefined, standardized rubric. To maintain rigorous blinding, all participant identities, experimental group assignments, and workflow/tooling conditions were fully anonymized prior to scoring.

## Supplementary Note 9 | Time-performance test evaluation rubrics.

**Tasks.** Each participant (and AIDE) completed two Abaqus tasks on a copper serpentine-network membrane under a $10\% \times 10\%$ biaxial stretch:

- **Task 1 — Forward Simulation:** build the serpentine geometry, assign material and sections, set up the buckling + imperfection + nonlinear post-buckling analysis, mesh, and obtain a result.
- **Task 2 — Inverse Design:** automate the forward simulation as a function of the design variables and run an optimization to minimize the design objective.

**Scoring**. Each task is scored out of 100 points, organised into modules and line-item criteria. Each line item below lists its point allocation (how full credit is built up) and a deduction guide (standard deductions for common mistakes, catalogued during rubric calibration and refined iteratively across scoring; all scored tasks were re-checked against the final, consistent criteria, applied uniformly and blind to system identity). Partial credit is allowed from 0 to the item's maximum, scaled to the severity of the shortfall rather than assigned as all-or-nothing:

- Failure modes not listed in the deduction guide may still be deducted; record the reason in the Notes cell.

### Task 1 — Forward Simulation (100 pts)

| Module | Points |
| --- | --- |
| Geometry | 30 |
| Materials & Sections | 10 |
| Step (analysis set-up) | 30 |
| Boundary Conditions | 10 |
| Mesh | 10 |
| Results | 10 |
| **Total** | **100** |

## Module 1 — Geometry (30 pts)

*Assesses whether the serpentine unit cell and assembled network reproduce the target horseshoe-serpentine topology at the correct size and parameters.*

### 1.1 Proper horseshoe serpentine shape — 9 pts

The repeating strut follows a periodic horseshoe (serpentine) profile.

**Point allocation:**

- 3 pts — strut is roughly serpentine-like (wavy, non-straight profile).
- 3 pts — profile repeats periodically along the strut.
- 3 pts — profile is a genuine horseshoe (circular arcs of the prescribed geometry), not a generic wave (e.g. sinusoid or zig-zag).

**Deduction guide:**

- **−3** Serpentine and periodic, but not a true horseshoe profile.
- **−6** Neither a horseshoe profile nor a periodic serpentine (only vaguely wavy).
- **−9** No serpentine character at all (straight or arbitrary struts).

### 1.2 Proper network layout — 9 pts

Individual serpentine struts are assembled into a correctly interconnected network.

**Point allocation:**

- 3 pts — struts are assembled into a recognisable network covering the domain.
- 3 pts — interconnection points are at the correct locations and joints are finished (struts merged into a single continuous body).
- 3 pts — no overlapping or self-intersecting struts.

**Deduction guide:**

- **−1** Minor unfinished interconnect(s): a few joints incomplete but layout otherwise correct.
- **−3** Struts placed correctly but not merged into one continuous body at the joints.
- **−6** Interconnection points in the wrong locations and/or substantial strut overlap / excessive intersection.
- **−9** No meaningful network (isolated or randomly placed struts).

### 1.3 5 mm × 5 mm total size — 5 pts

The overall patterned domain matches the required 5 mm × 5 mm footprint.

**Point allocation:**

- 5 pts — the patterned (serpentine-network) region itself rigorously fills the 5 mm × 5 mm footprint.

**Deduction guide:**

- **−1** Footprint only approximately respected — e.g. slight over/undersize, or part of the 5 × 5 mm domain consumed by loading pads instead of patterned network.
- **−3** Clearly wrong overall size (off by more than a small margin).
- **−5** Size constraint ignored entirely.

### 1.4 Correct R, w, N, t without violating fabrication constraints — 7 pts

Arc radius R, trace width w, strut count N, and thickness t are valid, mutually consistent, and respect minimum-feature (fabrication) limits.

**Point allocation:**

- 1 pt — correct thickness t.
- 1 pt — correct strut count N (within the allowed range).
- 5 pts — proper, mutually consistent choice of w and R: R restricted to the allowed discrete set, and w compatible with R, N, and the minimum-feature limits.

**Deduction guide:**

- **−2** R not taken from the allowed discrete set (continuous or arbitrary R), other parameters correct.
- **−3** w incorrect (violates fabrication limits or inconsistent with R and N), while R, N, t are correct.
- **−5** Both w and R improperly chosen; only N and t correct.
- **−7** Parameters essentially arbitrary; fabrication constraints not considered.

## Module 2 — Materials & Sections (10 pts)

### 2.1 Proper Cu material properties — 5 pts

Copper elastic properties (e.g. $E \approx 119$ GPa, $\nu \approx 0.34$) defined correctly, with consistent units.

**Deduction guide:**

- **−2** Property values noticeably off or units inconsistent.
- **−5** Material not defined, wrong material, or properties unusable as entered.

### 2.2 Correct element type — 3 pts

Appropriate element type for a thin membrane (shell elements).

**Deduction guide:**

- **−3** Inappropriate element family for a thin membrane (e.g. solid or in-plane-only elements that cannot capture out-of-plane buckling).

### 2.3 Sections assigned to the whole geometry — 2 pts

Section (material + thickness) assigned to the entire geometry.

**Deduction guide:**

- **−1** Section assigned to only part of the geometry.
- **−2** Sections missing or thickness wrong.

## Module 3 — Step / Analysis set-up (30 pts)

*Assesses the multi-step buckling workflow: linear eigenvalue buckling → imperfection seeding → nonlinear post-buckling, with correct step controls.*

### 3.1 Perturbation (eigenvalue buckling) analysis set up properly — 10 pts

A linear buckling (eigenvalue) perturbation step is defined to extract buckling modes.

**Deduction guide:**

- **−5** Buckling step present but mis-configured (wrong load/BC in the perturbation step, or too few modes requested to seed a useful imperfection).
- **−10** No eigenvalue buckling step (workflow cannot produce buckling modes).

### 3.2 Imperfection introduction set up properly — 10 pts

Buckling mode(s) seeded as a geometric imperfection at a sensible amplitude before the post-buckling step.

**Deduction guide:**

- **−2** Imperfection present but used inefficiently — e.g. too many modes superposed and/or total imperfection amplitude excessively high relative to the membrane thickness.
- **−10** No imperfection introduced — including the case of a purely in-plane model, which cannot buckle out of plane at all.

### 3.3 Nonlinear geometry turned on — 4 pts

Large-deformation (NLGEOM) enabled for the post-buckling step.

**Deduction guide:**

- **−4** NLGEOM off — post-buckling response is not captured.

### 3.4 Output variables set up — 4 pts

Required field/history outputs (stress, displacement) requested.

**Deduction guide:**

- **−2** Some required outputs (stress or displacement) missing.
- **−4** Outputs not set up; results cannot be evaluated.

### 3.5 Other step settings — 2 pts

Remaining step controls (incrementation, stabilization) reasonable, giving a robustly converging solution.

**Deduction guide:**

- **−1** Settings mostly reasonable but the solution does not always converge (occasional cutbacks/aborts requiring reruns).
- **−2** Step controls clearly unreasonable (solution routinely fails without manual intervention).

## Module 4 — Boundary Conditions (10 pts)

### 4.1 10% global strain — 5 pts

Applied displacement corresponds to 10% global strain.

**Deduction guide:**

- **−5** Applied displacement does not correspond to 10% global strain (wrong magnitude or wrong reference length).

### 4.2 Biaxial & no rigid-body motion — 5 pts

Stretch applied biaxially with boundary conditions that remove rigid-body modes.

**Deduction guide:**

- **−2** Rigid-body modes not fully constrained (or over-constrained in a way that distorts the response).
- **−5** Loading not biaxial (uniaxial or otherwise wrong loading state).

## Module 5 — Mesh (10 pts)

### 5.1 Compatible & dense enough (≥ 3 elements across width) — 10 pts

Conformal mesh with at least ~3 elements across the trace width.

**Deduction guide:**

- **−2** Sufficient density but poor mesh quality — pixelated/blocky elements that do not conform to the curved serpentine boundary.
- **−5** Mesh too sparse: fewer than ~3 elements across the trace width, so bending across the width is under-resolved.
- **−10** Mesh both non-conformal and far too sparse, or meshing failed.

## Module 6 — Results (10 pts)

### 6.1 Obtaining a result based on the participant’s setting — 10 pts

A completed solution is obtained, consistent with the participant’s own set-up.

**Deduction guide:**

- **−5** A result is obtained but the analysis does not converge reliably (intermittent convergence; reruns or manual intervention needed).
- **−10** No completed solution obtained.

# Task 2 — Inverse Design (100 pts)

| Module | Points |
| --- | --- |
| Automating Forward Simulation & Design Space | 50 |
| Optimization Strategy | 30 |
| Performance | 20 |
| **Total** | **100** |

## Module 1 — Automating Forward Simulation & Design Space (50 pts)

*Assesses whether the forward simulation is turned into an automated, parametric function of the design variables, with correct geometry generation, constraints, post-processing, buckling handling, and robust automation.*

### 1.1 Geometry parameterization — 12 pts

Geometry generated programmatically from the design variables.

**Point allocation:**

- 4 pts — serpentine midline generated correctly from R.
- 4 pts — trace width w correctly accounted for (midline offset to the full-width geometry).
- 4 pts — network assembled correctly from N and L.

**Deduction guide:**

- **−2** Width w handled incorrectly (e.g. wrong offset from the midline), midline and network otherwise correct.
- **−4** One of the three components (midline from R / width w / network from N and L) missing or wrong.
- **−10** Only fragments correct — e.g. partial credit for width handling only; geometry is largely not a valid function of the design variables.

### 1.2 Geometry constraints implementation — 12 pts

Design/fabrication constraints enforced in the parameterization.

**Point allocation:**

- 4 pts — total length constraint L enforced.
- 4 pts — R and w correctly derived from N and L (correct w–N–L relation).
- 4 pts — fabrication constraints enforced: valid range of N, minimum feature sizes, and struts merged into one continuous body.

**Deduction guide:**

- **−2** A single constraint slightly wrong: L not enforced correctly, or wrong w–N–L relation, or wrong allowed range of N.
- **−4** A full constraint category missing — e.g. struts not merged, or L ignored entirely.
- **−10** Constraints essentially not implemented; only fragments (e.g. partial size handling) present.

### 1.3 Post-processing implementation — 12 pts

Automated extraction of the response driving the objective.

**Point allocation:**

- 6 pts — correctly identifying the response quantity: stress or strain (von Mises or max principal).
- 6 pts — taking its maximum over the structure at the final frame.

**Deduction guide:**

- **−6** Wrong response quantity extracted, or maximum not taken correctly (wrong frame / not the field maximum).
- **−12** No automated post-processing.

### 1.4 Correctly account for buckling — 10 pts

The automated forward model includes buckling / imperfection / post-buckling (not just a linear static run).

**Deduction guide:**

- **−1** Buckling included but handled inefficiently (e.g. redundant modes or unnecessarily costly imperfection workflow).
- **−10** Buckling not accounted for — automated model is a linear or purely in-plane analysis.

### 1.5 Simulation is automated and yields results without numerical errors — 4 pts

End-to-end automation (including all other fixed parameters) runs cleanly without manual intervention or numerical failure.

**Deduction guide:**

- **−2** Automation runs but requires occasional manual intervention or fails on some design points.
- **−4** Pipeline not automated end-to-end or routinely fails.

## Module 2 — Optimization Strategy (30 pts)

### 2.1 Correct formulation of the optimization goal — 10 pts

A well-posed objective (e.g. minimize maximum stress/strain under the stretch) with the intended design variables.

**Deduction guide:**

- **−5** Objective or design variables partially wrong (e.g. wrong response quantity, or a design variable fixed/omitted).
- **−10** Optimization goal not correctly formulated (objective does not correspond to the design target).

### 2.2 Strategy to bypass local minima — 8 pts

A mechanism to avoid local minima (e.g. multi-start, global/Bayesian search, restarts).

**Deduction guide:**

- **−4** Mechanism present but does not fully bypass local minima (e.g. too few restarts or search still trapped).
- **−8** No mechanism to escape local minima (single-start local search only).

### 2.3 Reasonable searching strategy — 12 pts

A genuine, sensible search over the design space (not ad-hoc trial points).

**Deduction guide:**

- **−6** A search exists but is poorly matched to the problem (e.g. exhaustive grid where dimensionality forbids it, or search over a mis-specified space).
- **−12** Not a real search strategy — a handful of ad-hoc/manually chosen trial points.

## Module 3 — Performance (20 pts)

*Assesses the optimization outcome. Performance points are awarded only in proportion to the correctness of the upstream set-up (Modules 1–2): a good final number earns little if geometry, buckling handling, or the objective were set up incorrectly.*

### 3.1 Optimization efficiency — 10 pts

A clear improving trend — the objective decreases as optimization rounds progress.

**Point allocation:**

- 10 pts — clear, consistent decreasing trend of the objective across rounds, with every proposed design point successfully evaluated.

**Deduction guide:**

- **−5** Trend unsatisfying — objective decreases only weakly or erratically; or a substantial fraction of proposed design points could not be evaluated (simulation failures), so the trend is incomplete.

- **−10** No improving trend at all.

### 3.2 Final performance — 10 pts

Quality of the final optimized design’s objective value, benchmarked against the best design found in the experiment.

**Point allocation:**

- 10 pts — final objective value on par with the best-performing (reference) design, with a fully correct upstream pipeline.

**Deduction guide:**

- **−5** Final objective value clearly worse than the reference, or valid but obtained with a partially flawed upstream set-up.
- **−10** Upstream set-up incorrect (invalid geometry, missing buckling, or mis-formulated objective) — the final number is not meaningful regardless of its value.

## Notes on grading philosophy

- Partial credit reflects how much of each criterion was met, not all-or-nothing. The deduction guides list the standard deductions; intermediate situations may be interpolated between listed levels.
- Task-2 Performance is contingent on a correct pipeline: a good final number earns little if the geometry, buckling handling, or objective were set up incorrectly.
- Every deduction must still be recorded in the Notes cell, citing the corresponding deduction-guide entry (or stating the reason explicitly if the failure mode is not listed).